%% file: main.tex
\documentclass[letterpaper]{article} 
    
\ifdefined\aaaianonymous
    \usepackage[submission]{aaai2027}
\else
    \usepackage{aaai2027}
\fi

\usepackage[hyphens]{url}  
\usepackage{graphicx} 
\usepackage{amsmath}
\usepackage{array}
\usepackage{booktabs}
\usepackage{multirow}
\usepackage{amssymb}
\usepackage{natbib}  
\usepackage{caption} 
\newcolumntype{P}[1]{>{\raggedright\arraybackslash}p{#1}}

\title{GROVE: Rethinking Evaluation of Function-Conditioned Protein Design—Target Specificity or Reference Overlap?}

\input{authors}

\begin{document}

\maketitle

\begin{abstract}

Function-conditioned protein design turns a functional specification, such as a
natural-language description or a set of ontology terms, into a protein sequence
meant to carry that function. Benchmarks report protein--text alignment beside
foldability, novelty, and diversity, but broad coverage does not attribute a
high alignment score to its cause: it may reflect genuine response to the
target, resemblance to a protein already in the reference database, or broad
compatibility with many specifications. On public
PDFBench outputs, an exact-retrieval probe outscores the evaluated generators on
alignment in both task settings, while unconditioned protein language models
stay below the reference-similarity threshold yet rank their assigned
specification near chance among same-task alternatives. Removing near-duplicates
and establishing target specificity are therefore different requirements.
We introduce GROVE, which reports a candidate-level diagnostic vector built from
two complementary audits. \emph{Reference control} asks whether a candidate
favors its specification over a fixed control without closely matching a
declared reference. \emph{Same-task target ranking} asks whether its
specification outranks every alternative in the task. Structural and annotation
evidence is retained as separate supporting context. Under the PDFBench reference setting, conditioning a generator on
InterPro annotations improves both audits together, and GROVE separates three
cases that a single score conflates: exact retrieval, reference-distant but
specification-insensitive generation, and a scorer-consistent signature of
functional conditioning.
\end{abstract}

\section{Introduction}

\begin{figure*}[!t]
\centering
\includegraphics[width=\textwidth]{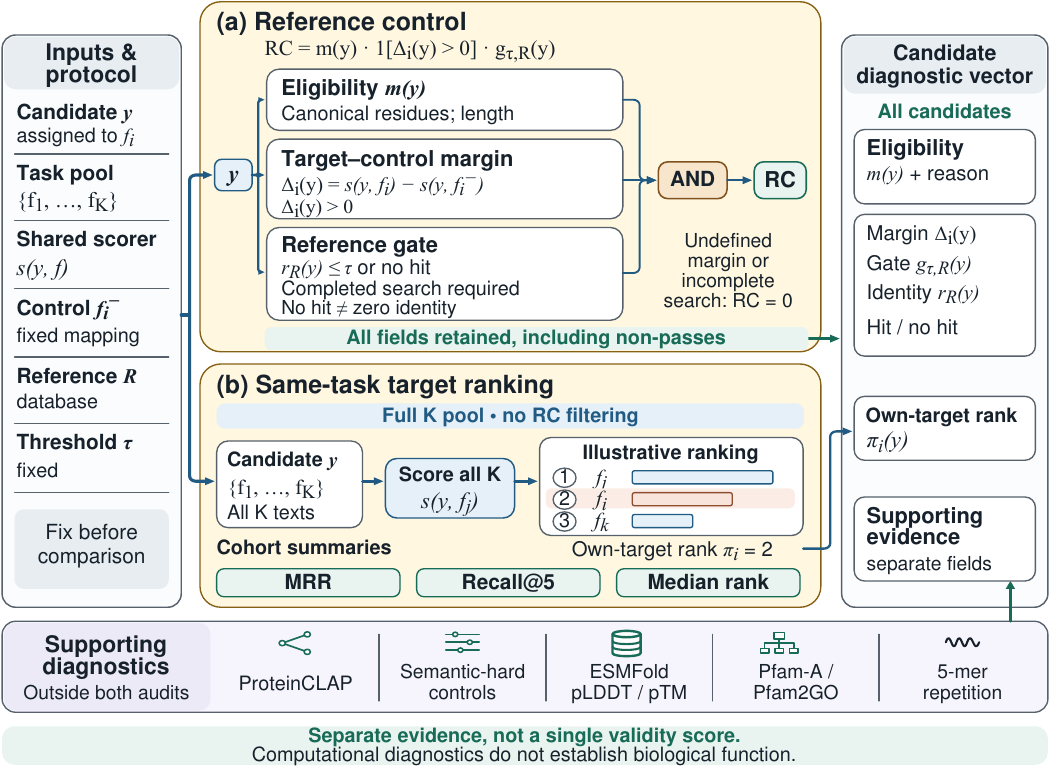}
\caption{Overview of GROVE. The framework reports two complementary core
audits---reference control and same-task target ranking---together with
supporting structural and annotation diagnostics. Their separately reported
outcomes form a candidate-level diagnostic vector rather than a scalar validity
score.}
\label{fig}
\end{figure*}

Function-conditioned protein design seeks to generate protein sequences that
satisfy a functional specification, such as a natural-language description,
Gene Ontology terms \cite{ashburner2000go,geneontology2026}, or InterPro
protein-family and domain annotations \cite{blum2025interpro}. Expressing desired
biological roles directly as conditioning information has motivated multimodal
systems that jointly model protein sequence, structure, and function
\cite{hayes2025esm3}. As these systems improve, evaluation must answer more than
whether a candidate receives a high score: it must determine what evidence
produced that score and whether the evidence is specific to the requested
function.

Current benchmarks already report candidate quality across several axes,
including protein--text alignment, predicted foldability, novelty, and
diversity \cite{kuang2025pdfbench}. Widening that panel does not by itself
attribute a score to its cause. Foldability concerns structural plausibility,
whereas alignment measures compatibility between a sequence and a functional
specification. Crucially, a high alignment score can arise because the candidate
responds specifically to the target, resembles an annotated reference protein,
or is broadly compatible with many specifications. Filtering out close
references addresses only the second possibility: a reference-distant candidate
may still fail to distinguish its assigned function from alternatives. The
central evaluation problem is therefore one of attribution---determining whether
a candidate's apparent success is supported by target-specific evidence rather
than reference overlap or nonspecific compatibility. This is the
shortcut-learning problem \cite{geirhos2020shortcut} in benchmark form, as
hypothesis-only baselines once revealed for natural language inference
\cite{gururangan2018annotation}: showing that a candidate is right for the
right reason \cite{ross2017right} requires controls that isolate the intended
signal.

To make this attribution explicit, we introduce GROVE
(\textbf{G}enerator \textbf{R}eference-\textbf{O}verlap
\textbf{V}ector \textbf{E}valuation), a candidate-level evaluation framework
that reports a short diagnostic vector instead of a scalar validity score. The
vector contains the separately reported outcomes of two complementary core
audits. \emph{Reference control} asks whether a candidate favors its assigned
specification over a fixed control without closely matching a declared
reference. \emph{Same-task target ranking} asks whether the assigned
specification scores above the alternative specifications in the same task.
Predicted structural quality and domain or ontology evidence are retained as
supporting diagnostics rather than treated as a third core audit. Because every
field is kept, a candidate that does not pass is attributable to a specific
cause---ineligibility, an unfavorable control margin, or reference
overlap---instead of an unexplained low score (Figure~\ref{fig}).

We apply GROVE to fixed public outputs from PDFBench. When evaluated on the same specifications, an
exact-reference retrieval probe surprisingly receives higher protein--text
alignment than the evaluated generators; on the keyword task, it also achieves
the strongest own-target ranking while exactly reproducing declared reference
proteins. This shows that target compatibility alone does not establish
independence from known references. The converse also occurs: unconditioned
protein language models remain below the declared reference-similarity threshold
but rank their assigned specifications near random among same-task alternatives.
Reference distance alone therefore does not establish target specificity. Nor
is the resulting gap confined to probes and controls: on the benchmark's own
published CFP-Gen outputs, three quarters of the candidates that clear the
declared reference-similarity filter still fail to place their assigned
specification in the top five of the 260-specification pool. In a matched ESM3
comparison under the PDFBench reference setting, conditioning on InterPro annotations improves both
reference-control passage and same-task target ranking, providing positive
evidence that the two audits register stronger use of functional conditioning.
The generation studies support this target-ranking evidence across three
seeds, external enzyme tasks, and ZymCTRL (Table~\ref{tab:new-ranking}).
Reference overlap and target specificity must therefore be evaluated jointly
but reported separately.

Our contributions are as follows:
\begin{itemize}
\item \textbf{An evaluation diagnosis.}
We show that exact-reference retrieval can dominate protein--text alignment,
while reference-distant unconditioned outputs can remain insensitive to
their assigned specifications. These opposing signatures expose a shared
attribution gap that alignment or reference distance alone cannot resolve.

\item \textbf{A candidate-level evaluation framework.}
We introduce GROVE, which reports reference control and same-task target
ranking as complementary core audits while retaining structural and
domain-level evidence as supporting diagnostics.

\item \textbf{An audit of a public benchmark.}
We instantiate GROVE on PDFBench and separate the diagnostic signatures of
exact retrieval, unconditioned generation, and explicit functional
conditioning. The benchmark audit is confined to fixed public outputs so
that every reported value in that audit is traceable to a released artifact. Because the
reference gate, control mapping, and ranking pool are declared rather than
assumed, the same protocol transfers to any benchmark that declares them.
ESM3 and ZymCTRL generation experiments support positive average
target-ranking effects under both scorers.

\end{itemize}

\section{Related Work}
\label{sec:related}

\paragraph{Function-conditioned protein generation.}
ProtGPT2 and ProGen2 generate plausible sequences without explicit functional prompts \cite{ferruz2022protgpt2,nijkamp2023progen2}. ProteinDT uses ProteinCLAP to connect text and sequence generation \cite{liu2025text}, while ESM3 jointly models sequence, structure, and function \cite{hayes2025esm3}. Evolutionary-context retrieval \cite{truong2025poet2}, structure--text alignment \cite{wu2025proteinlanguage}, and multimodal design-space studies \cite{hsieh2025multimodalplm} further develop functional modeling. These advances require evaluating response to the conditioning specification separately from sequence plausibility and foldability.

\paragraph{Evaluation of function-conditioned design.}
PDFBench evaluates description- and keyword-guided generation across alignment, foldability, similarity, novelty, diversity, and plausibility \cite{kuang2025pdfbench}; ProteinBench \cite{ye2024proteinbench} and PFMBench \cite{gao2025pfmbench} cover broader tasks. Their signals answer different questions: ProteinCLAP and ProTrek \cite{su2024protrek} measure sequence--text compatibility; reference identity depends on the database and search; structural confidence \cite{lin2023evolutionary} and annotations \cite{blum2025interpro} provide supporting evidence. Alignment and low reference identity alone establish neither target preference nor provenance.

\paragraph{Positioning of GROVE.}
GROVE complements system-level benchmark comparisons with candidate-level attribution: it separately reports reference overlap, target preference, and supporting evidence, distinguishing retrieval from reference-distant but specification-insensitive behavior.
\section{GROVE Method}
\label{sec:method}

For task \(t\), let \(\mathcal{F}_t=\{f_1,\ldots,f_K\}\) be the specification pool, \(y\) a candidate assigned to \(f_i\), and \(R\) the declared reference database. GROVE reports reference control (RC) and same-task target ranking as two core audits, with separate supporting diagnostics and no aggregate validity score.

\paragraph{Eligibility.}
The eligibility indicator \(m(y)\in\{0,1\}\) checks the accepted amino-acid
alphabet and the task-specific admissible length range. All candidates in the
prespecified reference-control audit set remain in its denominator, with
ineligible candidates counted as non-passes.

\subsection{Reference Control}
\label{sec:reference_control}

We use ProTrek for the primary protein--text score \(s(y,f)\) \cite{su2024protrek}. A prespecified fixed-point-free cyclic mapping \(c_t\) assigns each target one control:
\[
f_i^{-}=f_{c_t(i)}, \qquad c_t(i)\neq i.
\]
The experimental protocol specifies the cyclic offset.

The target--control margin is
\[
\Delta_i(y)=s(y,f_i)-s(y,f_i^{-}).
\]
A positive margin indicates that the candidate favors its assigned
specification over the corresponding fixed control.

Reference overlap is evaluated separately from the margin. For a completed
sequence search against \(R\), let \(\mathcal{H}_{R}(y)\) denote the returned
hits. When at least one hit is returned, the operational nearest-reference
identity is
\[
r_R(y)=
\max_{h\in\mathcal{H}_{R}(y)}
\operatorname{fident}(y,h),
\]
where identity is represented on \([0,1]\). At threshold \(\tau\), the
declared-reference gate is
\[
g_{\tau,R}(y)=
\begin{cases}
1,
& \mathcal{H}_{R}(y)=\emptyset,\\[1mm]
\mathbf{1}\!\left[r_R(y)\leq\tau\right],
& \mathcal{H}_{R}(y)\neq\emptyset.
\end{cases}
\]
A completed search with no returned hit therefore passes the operational gate,
but the outcome is retained as ``no hit'' rather than represented as identity
zero.

For defined margins and completed searches, complete reference-control passage is
\[
\mathrm{RC}_{i,\tau,R}(y)
=
m(y)\,
\mathbf{1}\!\left[\Delta_i(y)>0\right]\,
g_{\tau,R}(y).
\]
Undefined margins or incomplete searches give \(\mathrm{RC}_{i,\tau,R}(y)=0\). The passage rate averages this indicator over the prespecified audit set. Eligibility, margin, nearest-reference, and no-hit fields remain separate to identify non-pass causes.

\subsection{Same-Task Target Ranking}
\label{sec:target_specificity}

For candidate \(y\) assigned to \(f_i\), own-target rank over the full task pool is
\[
\pi_i(y)
=
1+
\sum_{\substack{j=1\\j\neq i}}^{K}
\mathbf{1}\!\left[s(y,f_j)>s(y,f_i)\right].
\]
The strict inequality gives tied specifications their minimum rank; rank \(1\) means no alternative scores higher.

For the \(N_t\) candidates with all \(K\) within-task scores defined, let
\(\pi_n\) denote the own-target rank of candidate \(n\). We report
\[
\begin{aligned}
\mathrm{MRR}_t
&=
\frac{1}{N_t}
\sum_{n=1}^{N_t}\frac{1}{\pi_n},\\
\mathrm{Recall@5}_t
&=
\frac{1}{N_t}
\sum_{n=1}^{N_t}
\mathbf{1}\!\left[\pi_n\leq 5\right].
\end{aligned}
\]
We additionally report the median own-target rank. All systems compared within
a task use the same specification pool and ranking scope.

\subsection{Robustness and Supporting Diagnostics}
\label{sec:supporting}

Scorer and control checks assess robustness; structural and annotation measurements provide context without entering either core audit. Annotation analysis distinguishes generic domain detection from recovery of reference-associated families or ontology terms \cite{blum2025interpro}.

The primary scorer, control mapping, specification pool, reference database,
and operating threshold are prespecified before system comparison.
Alternative controls, scorers, thresholds, and reference settings are used
only for sensitivity analyses.
\section{Experimental Setup}
\label{sec:setup}

We apply GROVE to fixed public PDFBench outputs in keyword- and description-guided tasks \cite{kuang2025pdfbench}, using exact-retrieval calibration, same-task ranking, and matched ESM3 comparisons. We fix candidate sets and target assignments before system comparison.

RC uses all manifest rows, counting ineligible or undefined cases as non-passes. Benchmark ranking independently uses complete within-task score vectors without RC filtering. We report each analysis's sample size and keep the two tasks separate.

\subsection{Benchmarks and Study Designs}

Keyword and description audits use CFP-Gen and ProDVa outputs, respectively. Table~\ref{tab:analysis_scopes} lists their prespecified study scopes.

\begin{table*}[t]
\centering
\footnotesize
\setlength{\tabcolsep}{5pt}
\begin{tabular}{@{}llrrr@{}}
\toprule
\textbf{Study design} & \textbf{Task} & \textbf{Specifications}
& \textbf{Candidate rows} & \textbf{Text-pool size} \\
\midrule
Exact-retrieval calibration & Keyword     & 131 & 262       & --  \\
Exact-retrieval calibration & Description & 325 & 650       & --  \\
Same-task ranking: system comparison & Keyword & 260 & 1{,}381 & 260 \\
Same-task ranking: output completion & Keyword & 260 & 780     & 260 \\
Same-task ranking: system comparison & Description & 300 & 900 & 300 \\
Matched ESM3 comparison     & Keyword     & 210 & 420       & 260 \\
\bottomrule
\end{tabular}
\caption{Prespecified scopes. Pool size counts same-task ranking texts. Keyword system comparison uses one candidate per specification; output completion uses all three retained responses. We analyze these scopes separately.}
\label{tab:analysis_scopes}
\end{table*}

\paragraph{Exact-retrieval calibration.}

We pair each annotated reference with its corresponding CFP-Gen or ProDVa output and apply the same eligibility, alignment, and reference-search pipeline to both. Exact retrieval calibrates alignment under maximal declared-reference overlap; it is not a generator baseline.

\paragraph{Same-task target ranking.}

The keyword ranking scope includes CFP-Gen, exact retrieval, unconditioned ESM3
\cite{hayes2025esm3}, ProGen2 \cite{nijkamp2023progen2}, ProtGPT2
\cite{ferruz2022protgpt2}, and InterPro-conditioned ESM3. Conditioned ESM3
receives InterPro family and domain annotations
\cite{blum2025interpro}. For models that receive no functional specification,
candidate--target assignments are fixed before scoring and serve as negative
controls. All keyword candidates are scored against the same pool of 260
specifications. The description audit analogously scores 900 fixed ProDVa
candidate rows against a pool of 300 descriptions.

\paragraph{Matched conditioning comparison.}

For the 210 keyword specifications with both conditioned and unconditioned ESM3 outputs available, each pair shares the 260-text pool, reference database, and threshold. We measure paired changes in complete RC and own-target ranking.

\paragraph{Paired generation.}

We conduct three paired generation studies: ESM3 on 205 keyword tasks with three
seeds (615 pairs), CARE-derived ESM3 on 64 enzyme tasks with two seeds
(128 pairs), and ZymCTRL on the same 64 tasks with two seeds (128 pairs)
\cite{yang2024care,munsamy2022zymctrl}.
ESM3 compares conditioned and unconditioned outputs with matched generation
settings; ZymCTRL compares correct and shuffled Enzyme Commission (EC)
labels. The keyword study uses the 260-text keyword pool, and the external
studies use 137 EC descriptions. Comparisons use paired effects within each
study. The external studies retain all planned outputs and assign zero
reciprocal rank and Recall@5 to invalid outputs. CARE-derived
ESM3 requires the requested sequence length and the 20 canonical amino acids;
ZymCTRL accepts canonical-amino-acid outputs of length 40--512.

\subsection{Metric Instantiation}

\paragraph{Eligibility and sequence quality.}

For the PDFBench task settings, the eligibility indicator \(m(y)\) accepts sequences containing only the 20
canonical amino acids and falling within the task-specific length range:
\(40\leq L\leq400\) for the keyword task and
\(40\leq L\leq600\) for the description task. We additionally flag candidates
whose 5-mer repeat burden exceeds \(0.15\). This sequence-quality diagnostic
does not alter eligibility or either core-audit outcome.

\paragraph{Protein--text scoring and controls.}

The temperature-scaled similarity logit from the same \texttt{ProTrek\_650M} checkpoint \cite{su2024protrek} supplies both margins and complete within-task scores. Within each task, all candidates and systems share the \(+7\) cyclic control mapping over prespecified task order:
\[
c_t(i)=1+\bigl((i-1+7)\bmod K\bigr).
\]

Under tie-free uniform ranking, the expected MRR and Recall@5 are \(0.024\)
and \(0.019\), respectively, for \(K=260\), and \(0.021\) and \(0.017\) for
\(K=300\).

\paragraph{Declared-reference search.}

We use MMseqs2 \texttt{easy-search} \cite{steinegger2017mmseqs2} against \(R_{\mathrm{PDF}}\), the 6{,}006 exactly deduplicated PDFBench sequences, and retain maximum returned-hit identity and distinct completed-search no-hit status as defined above.

Primary analyses use the declared-reference threshold \(\tau=0.5\).
Sensitivity analyses vary \(\tau\) from \(0.1\) to \(0.9\) and repeat the
search against a fixed Swiss-Prot snapshot containing 575{,}503 sequences.

\subsection{Sensitivity and Supporting Diagnostics}

Mutation stress tests and coverage-weighted overlap complement threshold and database sensitivity analyses in characterizing the reference gate's operating boundary.

ProteinCLAP \cite{liu2025text} margins test scorer sensitivity; primary-scorer margins against prespecified semantic-hard controls test control sensitivity. ESMFold \cite{lin2023evolutionary} supplies local mean pLDDT (divided by \(100\)) and global pTM confidence. HMMER searches against Pfam-A provide domain and Pfam2GO evidence.

\subsection{Statistical Analysis}

We compute tie-aware Spearman correlations using average ranks. Paired and
multirow comparisons use cluster bootstrap resampling at the specification
level, preserving all within-specification rows and pairings; the matched ESM3
comparison uses 10{,}000 resamples of the 210 paired specifications. Marginal
proportions carry Wilson 95\% intervals
\cite{wilson1927probable}. Tasks and study designs are analyzed separately
rather than pooled into an overall generator ranking.

For the paired generation studies, 10{,}000 task-cluster bootstrap resamples retain both
arms and all seeds of each sampled task, yielding pointwise 95\% intervals.

\section{Results}
\label{sec:results}

\begin{table}[t]
\centering
\footnotesize
\setlength{\tabcolsep}{2.6pt}
\begin{tabular}{@{}lrrrr@{}}
\toprule
\textbf{System} & \(N\) & \textbf{Margin} & \textbf{Gate} & \textbf{MRR} \\
\midrule
Retrieval          & 131 & \textbf{0.939} & \textbf{0.000} & 0.425 \\
CFP-Gen            & 260 & 0.773 & 0.812 & 0.190 \\
ESM3 (InterPro)    & 210 & 0.724 & 0.876 & 0.152 \\
ESM3 (uncond.)     & 260 & 0.531 & 0.988 & 0.026 \\
ProGen2 (uncond.)  & 260 & 0.469 & 0.958 & 0.024 \\
ProtGPT2 (uncond.) & 260 & 0.504 & 0.950 & 0.021 \\
\bottomrule
\end{tabular}
\caption{Values behind Figure~\ref{fig:plane}. Margin is the fraction with
\(\Delta_i(y)>0\), Gate is declared-reference passage, and complete RC averages
the candidate-level conjunction of eligibility, a positive margin, and
reference-gate passage. \(N\) is each system's prespecified scope; every
candidate is ranked against the same 260-text keyword pool.}
\label{tab:target-specificity}
\end{table}

\begin{table}[t]
\centering
\footnotesize
\setlength{\tabcolsep}{3.4pt}
\begin{tabular}{@{}lrrrr@{}}
\toprule
 & \textbf{Uncond.} & \textbf{InterPro} & \(\Delta\) & \textbf{95\% CI} \\
\midrule
Margin       & 0.509 & 0.724 & \(+0.214\) & $[0.133,\,0.295]$ \\
Gate         & 0.991 & 0.876 & \(-0.114\) & $[-0.162,-0.067]$ \\
Complete RC  & 0.495 & 0.633 & \(+0.138\) & $[0.057,\,0.224]$ \\
\midrule
MRR          & 0.021 & 0.152 & \(+0.131\) & $[0.092,\,0.171]$ \\
Recall@5     & 0.014 & 0.219 & \(+0.205\) & $[0.148,\,0.267]$ \\
\bottomrule
\end{tabular}
\caption{InterPro conditioning on paired ESM3 outputs for 210 specifications, with specification-cluster bootstrap intervals. Positive-margin passage increases, reference-gate passage decreases, and complete-RC passage rises.}
\label{tab:esm3-tradeoff}
\end{table}

\begin{table*}[t]
\centering\footnotesize
\setlength{\tabcolsep}{5pt}
\begin{tabular}{@{}llrrrr@{}}
\toprule
Study & Scorer & Uncond./shuffled MRR & Cond./correct MRR & $\Delta$MRR & 95\% CI \\
\midrule
ESM3, 205 tasks $\times$ 3 seeds & ProTrek & 0.0158 & 0.1608 & $+0.1449$ & $[0.1141,0.1778]$ \\
 & ProteinCLAP & 0.0173 & 0.0976 & $+0.0803$ & $[0.0582,0.1046]$ \\
CARE-derived ESM3, 64 $\times$ 2 & ProTrek & 0.0334 & 0.3577 & $+0.3243$ & $[0.2388,0.4118]$ \\
 & ProteinCLAP & 0.0332 & 0.1446 & $+0.1114$ & $[0.0548,0.1760]$ \\
ZymCTRL, 64 $\times$ 2 & ProTrek & 0.0462 & 0.6736 & $+0.6274$ & $[0.5316,0.7206]$ \\
 & ProteinCLAP & 0.0407 & 0.1675 & $+0.1269$ & $[0.0639,0.1960]$ \\
\bottomrule
\end{tabular}
\caption{Paired generation supports average target-ranking gains under both
scorers. Both arms use the intended task target; $\Delta$MRR is
conditioned/correct minus unconditioned/shuffled. Intervals use task-cluster
resampling. ZymCTRL intervals are descriptive because the 64-task expansion
followed inspection of a 16-task pilot.}
\label{tab:new-ranking}
\end{table*}

\subsection{Same-Task Ranking Exposes a Target-Specificity Gap}

We first complete the published CFP-Gen retrieval evaluation on the same 780
retained IPR+GO outputs, comprising three candidates for each of 260
specifications. Every candidate is scored against all 260 same-task texts.

\begin{figure*}[!t]
\centering
\includegraphics[width=\textwidth]{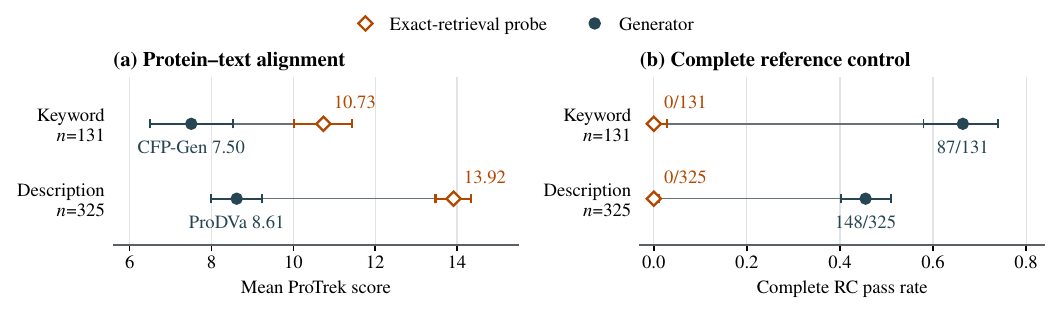}
\caption{Exact-retrieval calibration on 131 keyword-guided and 325
description-guided specifications. Retrieval receives higher mean
protein--text alignment than the generator in both settings (a), yet no
retrieved sequence passes complete reference control (b). Bars are paired
bootstrap (a) and Wilson (b) \(95\%\) intervals.}
\label{fig:flip}
\end{figure*}

The published metrics and GROVE diagnostics answer different questions:
Novelty-Seq is defined relative to UniProtKB rather than the benchmark
reference set, and Retrieval Accuracy uses \(T-1\) sampled negatives rather
than the complete pool.

Published Normal Retrieval Accuracy already declines as the sampled comparison
set grows, from \(57.95\%\) at \(T=4\) to \(35.51\%\) at \(T=20\). Same-task
ranking is the limit of that protocol: it replaces the \(T-1\) sampled
negatives with the complete within-task pool and reports rank-sensitive
statistics rather than a top-1 rate. Measured against all 259 alternatives,
\(9.74\%\) of candidates rank their assigned specification first,
\(28.08\%\) place it in the top five, and the median own-target rank is
\(19.5\).

GROVE scores the annotated reference protein through the identical pipeline,
so it also supplies a calibration baseline. Against the same 260-text pool---on
the 131 specifications carrying an annotated reference---that protein reaches
Recall@1 \(0.290\) and Recall@5 \(0.573\) at median rank \(4\). That the baseline is itself far from perfect is the point:
generator values become interpretable against it rather than against a nominal
\(1.0\).

It also identifies where the scorer demonstrably resolves the pool. On the
\(75/131\) specifications whose own reference ranks in the top five, CFP-Gen
reaches MRR \(0.299\) against \(0.249\) over all reference specifications,
while the unconditioned models stay at \(0.015\)--\(0.038\) either way.
Restricting to the calibrated subset sharpens the separation rather than
removing it---the opposite of what a scorer-error explanation predicts.

Reference-gate passage does not close that gap. Of the \(620/780\) candidates
passing the declared-reference gate, 154 place their assigned specification in
the top five, a rate of \(0.248\) against the baseline's \(0.573\).

\subsection{Alignment Favors Exact Retrieval Despite Maximal Reference
Overlap}

Exact retrieval returns the declared reference associated with each
specification and provides a direct calibration probe for protein--text
alignment. On 131 shared keyword specifications, retrieval receives a higher
mean ProTrek score than CFP-Gen (\(10.73\) versus \(7.50\)). All 131 retrieved
references nevertheless fail the declared-reference gate and consequently
complete RC. CFP-Gen passes the gate for \(105/131\) candidates and complete
RC for \(87/131\) (Figure~\ref{fig:flip}).

The same diagnostic signature appears on 325 description-guided
specifications. Retrieval receives a mean ProTrek score of \(13.92\), compared
with \(8.61\) for ProDVa, while again obtaining zero reference-gate and
complete-RC passage. ProDVa reaches passage rates of \(0.511\) and \(0.455\),
respectively. Across both task settings, protein--text alignment therefore
favors an output with maximal declared-reference overlap.

ProTrek's protein--text matching objective explains high scores for the descriptions' own reference proteins. This expected behavior does not itself indicate scorer failure; the concern is its interpretation as evidence of successful design. Alignment alone cannot distinguish specification-driven design from copying the corresponding reference.

\subsection{Reference-Gate Passage Alone Does Not Establish Target
Specificity}

The opposite diagnostic signature appears among unconditioned generators. On
the fixed pool of 260 keyword specifications, tie-free uniform ranking has
expected MRR \(0.024\) and Recall@5 \(0.019\). Unconditioned ESM3, ProGen2,
and ProtGPT2 pass the declared-reference gate at rates of
\(0.950\)--\(0.988\), yet their MRR values remain between \(0.021\) and
\(0.026\), close to the uniform baseline. Reference-gate passage alone
therefore provides no evidence that these candidates prefer their assigned
specifications.

Function-conditioned outputs differ: CFP-Gen and InterPro-conditioned ESM3
reach MRR \(0.190\) and \(0.152\), while the retrieval baseline reaches
\(0.425\) with zero gate passage (Table~\ref{tab:target-specificity}).

\begin{figure}[t]
\centering
\includegraphics[width=\columnwidth]{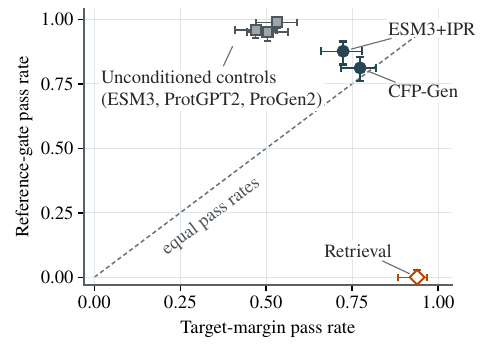}
\caption{The two reference-control components span a plane, not one axis.
Retrieval prefers its own target yet never clears the gate; the unconditioned
controls do the reverse; the conditioned generators clear both. Bars are
Wilson \(95\%\) intervals. Scopes are the per-system ones of
Table~\ref{tab:target-specificity}.}
\label{fig:plane}
\end{figure}

Reporting the two components separately splits the systems into three groups
(Figure~\ref{fig:plane}). Retrieval clears the target--control margin for
\(0.939\) of its candidates and the gate for none; the unconditioned models
invert this, clearing the gate at \(0.950\)--\(0.988\) but the margin at only
\(0.469\)--\(0.531\); the conditioned generators clear both. Because the
per-system scopes differ, these rates are read within a system, not ranked
across the column. A single score reports one component and hides the other.

\subsection{InterPro Conditioning Improves Both Core Audits}

The matched ESM3 comparison asks whether functional conditioning is reflected
in both GROVE audits. Under the PDFBench reference setting, across
210 paired keyword specifications scored on the common 260-text pool, InterPro conditioning improves complete-RC passage and
every ranking statistic, and median own-target rank falls from \(140\) to
\(32\).

Conditioning increases positive-margin passage but reduces reference-gate passage as outputs more closely resemble known proteins (Table~\ref{tab:esm3-tradeoff}). Complete-RC passage nevertheless rises; reporting this net change alone conceals the opposing component changes.

\subsection{Ranking Gains Extend Across Settings}
\label{sec:new-ranking}

Functional conditioning improves average target ranking in three paired
generation comparisons (Table~\ref{tab:new-ranking}). Both scorers give positive pooled
MRR differences in the three-seed ESM3 experiment. Each of its three
seeds also has a positive difference with a pointwise interval above zero
under both scorers. The CARE-derived ESM3 study supports this ranking effect on an external
enzyme-task source, while the ZymCTRL comparison tests a second generator
with a different conditioning interface.

ZymCTRL's shuffled outputs also respond to the labels they receive. Scoring
them against those supplied labels yields MRR 0.6901 under ProTrek and 0.1774
under ProteinCLAP, compared with 0.0462 and 0.0407 against the assigned task
targets. This auxiliary comparison supports label response within the same outputs.

These comparisons strengthen the evidence for average scorer-measured target
response across seeds, task sources, and generator contrasts.

\subsection{Robustness and Complementary Structure Evidence}

\paragraph{Sensitivity to the reference setting.}

Exact retrieval stays at zero complete RC throughout \(\tau\in[0.1,0.9]\), by
construction: its maximum returned-hit identity is \(1.0\). The substantive
check is the database swap---retrieval is still rejected against Swiss-Prot,
and the two databases agree on \(86.9\%\) of reference-gate labels across the
651 rerun rows.

Generator-level rates depend more strongly on the declared setting. At
\(\tau=0.5\), CFP-Gen shows higher complete-RC passage than unconditioned
ProtGPT2 against the PDFBench reference set (\(0.612\) versus \(0.465\)),
whereas the ordering reverses against the fixed Swiss-Prot snapshot
(\(0.408\) versus \(0.458\)): absolute generator rates and ordering must be
read relative to the declared database and threshold.

\paragraph{Cross-scorer sensitivity.}

Re-scoring the same 1{,}680 candidates with ProteinCLAP
yields a positive target--control margin for \(0.809\) of them, against
\(0.843\) under ProTrek, and the two scorers agree on the sign of the margin
for \(0.773\) (CI \([0.754,0.793]\)). The positive-margin conclusion therefore holds under both scorers.
The two margins correlate at \(\rho=0.382\); full-pool ranking comparisons
below test target-ranking agreement directly. The exact-retrieval diagnosis depends on a sequence-identity search rather
than on the alignment model.
Structure stays supporting context: pLDDT and alignment
disagree for \(28.8\%\) of a stratified 451-candidate subset.

Full-pool ranking also supports the conditioning effect under
ProteinCLAP. On the 210 matched pairs, its MRR rises from 0.0164 to 0.1094,
a paired gain of 0.0930 $[0.0658,0.1225]$.
This extends the ProTrek result to a second scorer for the same
ranking endpoint.

\paragraph{Ranking gains survive pool changes.}

Text deduplication leaves 195 texts and preserves positive MRR gains of
0.1384 under ProTrek and 0.1077 under ProteinCLAP on all 210 matched pairs.
Further exclusions based on full GO/InterPro label coverage leave 166--195
texts per target, with gains of 0.2357 and 0.1704; all four intervals exclude
zero. These are paired comparisons within each pool;
smaller pools can mechanically raise absolute MRR.

\paragraph{Gains persist beyond extreme repetition.}

A post-hoc sensitivity analysis excludes pairs where either output has a
single-residue fraction of at least 90\%, retaining 153 pairs from 115 tasks.
Task-equal MRR gains remain positive: 0.2057 $[0.1478,0.2676]$ under ProTrek
and 0.0981 $[0.0590,0.1425]$ under ProteinCLAP. All outputs remain in the
primary analysis. This subset supports an effect beyond extreme repetition;
sequence complexity can still contribute to the full-cohort difference.

\section{Discussion and Conclusion}
\label{sec:discussion}

GROVE distinguishes retrieval, reference-distant generation without target preference, and generation with target response and reference-gate passage, providing an auditable basis for comparison. Retrieval scores well on alignment and ranking despite maximal overlap; distant unconditioned controls lack target preference; conditioning improves both audits under the PDFBench reference setting. Generation experiments further support positive target-ranking effects across seeds, external tasks, and a second generator.

\paragraph{Implications and scope.}

Benchmarks should include exact retrieval and unconditioned controls, report full-pool ranking when tractable, and document reference databases, searches, and thresholds \cite{mitchell2019model,gebru2021datasheets}. Our evidence covers fixed PDFBench outputs, keyword generation, and CARE-derived enzyme experiments under declared scorers, pools, databases, and thresholds. GROVE diagnoses benchmark evidence; it establishes neither biological activity, de novo provenance, training-data absence, nor universal generator rankings. Experimental functional validation remains necessary.

\section*{Acknowledgments}
This paper is partially supported by the National Natural Science
Foundation of China with Grant Number 62276002.

\bibliography{grove}

\clearpage
\appendix
\setcounter{table}{0}
\renewcommand{\thetable}{S\arabic{table}}
\setcounter{figure}{0}
\renewcommand{\thefigure}{S\arabic{figure}}
\setcounter{equation}{0}
\renewcommand{\theequation}{S\arabic{equation}}
\twocolumn[\section*{Supplementary Material}]
\input{supplement_body}
\end{document}

%% file: authors.tex
\author{
Leandro Yu Jin Liang\textsuperscript{\rm 1}, Bin Feng\textsuperscript{\rm 1}, Zi-Ang Ma\textsuperscript{\rm 2},\\
Jingyu Liu\textsuperscript{\rm 1}\protect\thanks{Corresponding authors.}, Ming Zhang\textsuperscript{\rm 1}\footnotemark[1]
}
\affiliations{
\textsuperscript{\rm 1}State Key Laboratory of Multimedia Information Processing, School of Computer Science,\\
PKU-Anker LLM Lab, Beijing Key Laboratory of Software and Hardware\\
Cooperative Artificial Intelligence Systems,\\
Peking University, Beijing, China\\
\textsuperscript{\rm 2}Health Science Center, Peking University\\
leandroyu25@stu.pku.edu.cn, jingyu.liu@pku.edu.cn, mzhang\_cs@pku.edu.cn
}

%% file: supplement_body.tex
\noindent
This supplement gives the detailed scopes and intervals behind the main paper.
It also records sensitivity analyses and reproducibility settings. The
benchmark analyses use retained candidate scores. Scorer-based sensitivity
analyses specify their scoring passes; other analyses reuse the declared
candidate pools. Sections L--Q report reference searches, paired generation
experiments, and task-cluster intervals. Section~R gives the corresponding
reproducibility index.
ProteinCLAP supplies the
alternative protein--text scorer \cite{liu2025text}, while ProTrek and MMseqs2
supply alignment scores and reference searches.
Benchmark marginal proportions use Wilson $95\%$ confidence intervals \cite{wilson1927probable}.
``Below threshold'' means maximum returned MMseqs2 local identity $\le 0.5$
under the named database and settings, with no coverage minimum; it is not proof
of de novo origin or independence from known sequences. Reference control (RC)
denotes the three-condition core audit defined in the main paper. Same-task
target ranking and the supporting diagnostics stay separate from it; GROVE does
not combine them into a scalar functional-validity verdict.

\paragraph{Scope note on candidate prioritization.}
Sections~D--F, together with the composite criterion opening Section~H,
additionally report an \emph{optional} use case: when several
candidates exist for one specification, the reference-control fields alone can
rank them. Target ranking and every supporting diagnostic are withheld from
that choice. The main paper makes no claim about this use case. Its results
rest on the two core audits, and this material is retained only because the
corresponding artifacts are retained.

\section{A.\quad Claim-to-Artifact Map and Scoring-Scope Inventory}

Table~\ref{tab:s-claim-artifact} maps each reported claim or analysis to its
locked scope and artifacts. Data availability and comparison type fix these
scopes, not post-hoc filtering. The main paper keeps only the compact
claim-to-scope map; this table gives the benchmark inventory. Section~R and
Table~\ref{tab:s-extended-artifacts} map the generation and sensitivity analyses to their sources. The
two rows marked as the optional use case belong to the candidate-prioritization
material scoped above and support no main-paper claim.

\begin{table*}[t]
\centering\small
\begin{tabular}{P{0.18\textwidth}P{0.19\textwidth}P{0.21\textwidth}P{0.32\textwidth}}
\toprule
Claim or reported analysis & Locked scope & Metric & Primary artifacts \\
\midrule
Structure and alignment differ & 451 capped stratified candidates & pLDDT--ProTrek correlation; median-bin disagreement &
\path{grove_w1_final_claim_audit.json}; \path{grove_w1_subset_lg.csv}; \path{grove_w1_protrek_lg.csv} \\
Returned reference matches coincide with higher alignment & 451 diagnostic; CFP-Gen internal subset & no-hit/hit means; within-hit Spearman correlation &
\path{grove_reference_hit_censoring_audit.json}; \path{grove_reference_fasta_audit.json}; \path{grove_swissprot_novelty_check.json} \\
Exact retrieval fails reference control & 131 keyword specs; 325 description specs & ProTrek alignment vs. RC pass rate &
\path{grove_w2_leaderboard.json}; \path{grove_w2_prodva_leaderboard.json}; \path{grove_remote_reviewer_hardening_analysis.json} \\
Target specificity is separate & 3{,}061 candidates across 260-text keyword and 300-text description pools & MRR; Recall@1/5 &
\path{grove_target_specificity_protrek.csv}; \path{grove_target_specificity_protrek_summary.json} \\
Transparent selection \emph{(optional use case)} & 260 keyword \(\times\)3; 300 description \(\times\)3 &
RC, Hard-RC, Consensus-RC, paired deltas &
\path{grove_method_hardlc_summary.json}; \path{grove_reviewer_bestofn_sweep.json}; \path{grove_aulc_threshold_summary.json}; \path{grove_reviewer_paired_significance.json} \\
Supporting evidence \emph{(optional use case)} & selected policy rows & ESMFold, Pfam/GO, ProteinCLAP &
\path{grove_cross_scorer_robustness.json}; \path{grove_hmmer_domain_recovery.json}; \path{grove_hmmer_target_overlap.json}; \path{grove_ontology_axis.json}; \path{remote_claim_rescue/grove_hmmer_kw_full_pool.csv} \\
Conditioning diagnostic & 210 paired ESM3 specs & paired RC and ProTrek-alignment contrasts &
\path{grove_esm3_conditioned_matched_audit.json}; \path{grove_esm3_conditioned_paired_rows.csv} \\
\bottomrule
\end{tabular}
\caption{Claim-to-artifact map. Every literal file name is relative to
\texttt{data/processed/}.}
\label{tab:s-claim-artifact}
\end{table*}

\newpage
\paragraph{Operational protocol contract.}
The scorers use the stored \texttt{function\_text}. Keyword and description
pools select the control at circular offset \(+7\) within each task; checked
W2/W3 artifacts contain no exact text matches. The diagnostic subset applies
the same offset to its global pool and has three positive-equals-control rows
among 451, each with zero margin. Neither rule minimizes Jaccard similarity.
The separate semantic-hard audit selects the remaining same-task text with the
largest token Jaccard score plus a shared-stem bonus after excluding
alternatives that contain the full positive token set. Its stoplist, delimiter
rules, and stems are string heuristics rather than an ontology. The following
files retain row, tie, source-hash, and exact-control checks:
\path{grove_protocol_contract_audit.json} and
\path{grove_protocol_source_audit.json}.

For target specificity, each candidate competes against all specification-keyed
texts in its task pool. Rank is one plus the number of strictly larger scores,
so ties share the better rank; summaries are candidate-weighted. The main
reference-match score is the maximum returned MMseqs2 \texttt{fident}, without
a coverage minimum. The adversarial suite instead reports coverage-weighted
risk. Diagnostic-subset rates are not prevalence estimates because sampling is
capped by task and repeat class. Unconditioned-LM baselines use fixed-seed,
model-specific unconditional prompts recorded in the generation runners.

\section{B.\quad Full-Pool Keyword Diagnostics}

\begin{figure*}[t]
\centering
\includegraphics{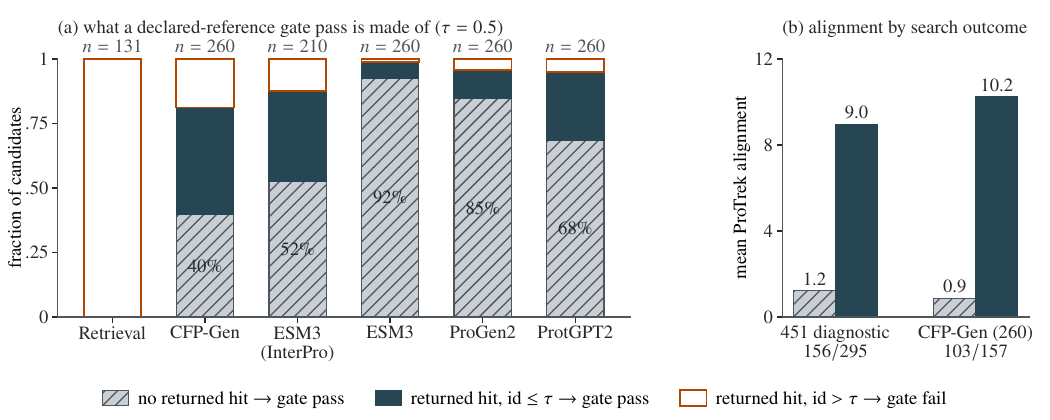}
\caption{What a declared-reference gate pass is made of at \(\tau=0.5\). The
gate passes a candidate when the completed search returns no hit at all or when
it returns a hit at identity \(\le\tau\); the reported gate rate is their sum
(a). The two are not the same evidence. For unconditioned ESM3, \(92.3\%\) of
candidates return no hit, so \(93.4\%\) of its \(0.988\) gate rate is an empty
search rather than a measured low identity, whereas CFP-Gen splits roughly
evenly between the two. Candidates whose search returns no hit also receive
markedly lower ProTrek alignment (b). Recomputed from the retained
nearest-reference tables; reuses retained scores.}
\label{fig:s-gate}
\end{figure*}

Table~\ref{tab:s-full-pool} reports four systems on the same full
260-specification keyword pool. CFP-Gen uses function conditioning; ProtGPT2,
ProGen2, and ESM3 use no function conditioning. Their RC pass rates range from
$0.45$ to $0.61$, and their below-threshold rates range from $81\%$ to $99\%$.
Unconditioned ESM3 has the highest below-threshold rate and the lowest ProTrek
alignment, which separates these two measurements. The main paper reports the
matched retrieval calibrations and the paired ESM3 conditioning diagnostic.
Figure~\ref{fig:s-gate} decomposes the below-threshold column: a gate pass is
either a completed search that returned no hit or a returned hit at identity
\(\le\tau\), and the two carry different evidence.

\begin{table}[t]
\centering
\small
\setlength{\tabcolsep}{2.5pt}
\begin{tabular}{@{}lrrr@{}}
\toprule
System & \shortstack{ProTrek\\alignment} &
\shortstack{RC pass\\rate} & \shortstack{\% below\\\(\tau\)} \\
\midrule
CFP-Gen                  & 6.51  & \textbf{0.612} & 81\% \\
Unconditioned ESM3     & $-0.38$ & 0.512 & \textbf{99\%} \\
Unconditioned ProGen2  & $-0.15$ & 0.454 & 96\% \\
Unconditioned ProtGPT2 & $-0.09$ & 0.465 & 95\% \\
\bottomrule
\end{tabular}
\caption{Full-pool keyword diagnostic. Every row contains one candidate for
each of the same 260 specification identifiers. Matched retrieval calibrations
and paired ESM3 conditioning appear in the main paper.}
\label{tab:s-full-pool}
\end{table}

\paragraph{Full ranking statistics for the keyword system comparison.}
Table~\ref{tab:s-rank-full} completes the main-paper system table with
Recall@5 and median own-target rank.

\begin{table}[t]
\centering\small
\begin{tabular}{@{}lrrrr@{}}
\toprule
System & \(N\) & MRR & R@5 & Median \\
\midrule
Retrieval          & 131 & 0.425 & 0.573 & 4 \\
CFP-Gen            & 260 & 0.190 & 0.273 & 18 \\
ESM3 (InterPro)    & 210 & 0.152 & 0.219 & 32 \\
ESM3 (uncond.)     & 260 & 0.026 & 0.027 & 131 \\
ProGen2 (uncond.)  & 260 & 0.024 & 0.019 & 134 \\
ProtGPT2 (uncond.) & 260 & 0.021 & 0.015 & 134 \\
\bottomrule
\end{tabular}
\caption{Same-task ranking on the fixed 260-text keyword pool, per system
prespecified scope. Lower median rank is better. Under tie-free uniform
ranking the expected MRR and Recall@5 are $0.024$ and $0.019$.}
\label{tab:s-rank-full}
\end{table}

\begin{figure}[t]
\centering
\includegraphics{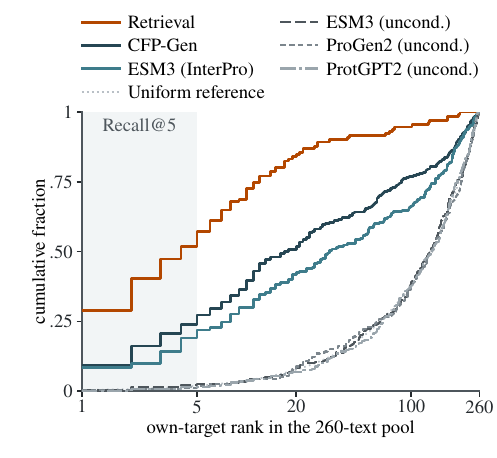}
\caption{Cumulative empirical distributions of own-target rank on the fixed
260-text keyword pool. Step curves farther left and higher place a larger
fraction of candidates near the top of the same-task ranking; the pale band
marks ranks 1--5 used by Recall@5. Exact retrieval is highly
target-specific but fails the reference-similarity condition; CFP-Gen and
InterPro-conditioned ESM3 rank their assigned specifications above the three
near-uniform unconditioned-LM baselines. The dotted diagonal is the tie-free
uniform reference. Each curve uses its prespecified scope: retrieval
\(n=131\), CFP-Gen \(n=260\), InterPro-conditioned ESM3 \(n=210\), and each
unconditioned LM \(n=260\). Recomputed from the retained all-text scoring
matrix; reuses retained scores.}
\label{fig:s-rank-distribution}
\end{figure}

\section{C.\quad Published PDFBench Metrics on the Same 780 Outputs}

This section places the published PDFBench metrics and the GROVE same-pool
diagnostics side by side for the identical 780 retained CFP-Gen IPR+GO
candidates, three responses for each of 260 keyword specifications. The main
paper cites the Normal Retrieval Accuracy series; all nine difficulty and pool
settings are reported here so that no single column is selected.

\paragraph{Provenance.}
The values in Table~\ref{tab:s-pdfbench-published} are source-locked published
values, not a local rerun. They correspond to the public PDFBench results and
to code commit \texttt{ae5a6d35}. Each of the 780 local candidate sequences
matches the official input record exactly. The declared reference set is the
6{,}006-sequence PDFBench-derived FASTA whose count and hash are recorded in
Table~\ref{tab:s-provenance}.

\paragraph{Scale warning.}
The published ProTrek Score and the local ProTrek logit come from different
scoring pipelines and lie on different scales. They appear in separate tables
and must not be differenced or ranked against each other.

\begin{table}[t]
\centering
\small
\setlength{\tabcolsep}{3pt}
\begin{tabular}{@{}llrr@{}}
\toprule
Metric & Setting & Value & SD \\
\midrule
ProTrek Score & --- & 11.68 & 0.15 \\
\midrule
Novelty-Seq & Easy & 65.78 & 1.27 \\
            & Hard & 54.72 & 1.90 \\
\midrule
Retrieval Acc. (Soft)   & \(T=4\)  & 73.97 & 1.60 \\
                        & \(T=10\) & 63.46 & 2.00 \\
                        & \(T=20\) & 59.23 & 1.54 \\
\midrule
Retrieval Acc. (Normal) & \(T=4\)  & 57.95 & 1.94 \\
                        & \(T=10\) & 45.77 & 1.92 \\
                        & \(T=20\) & 35.51 & 3.11 \\
\midrule
Retrieval Acc. (Hard)   & \(T=4\)  & 29.36 & 1.46 \\
                        & \(T=10\) & 15.00 & 0.00 \\
                        & \(T=20\) & 11.54 & 0.77 \\
\bottomrule
\end{tabular}
\caption{Published PDFBench values for CFP-Gen IPR+GO on 260 keyword
specifications with three responses each. Novelty-Seq and Retrieval Accuracy
are percentages; ProTrek Score is a similarity score on the published scale and
is not comparable to the local logit in
Table~\ref{tab:s-grove-same-pool}. SD is across the three responses.}
\label{tab:s-pdfbench-published}
\end{table}

\paragraph{Protocol distinctions.}
Novelty-Seq searches UniProtKB and reports continuous Easy and Hard novelty,
whereas the declared-reference gate tests identity \(\le 0.5\) against the
6{,}006 declared references. Retrieval Accuracy holds the candidate fixed and
scores its own specification against \(T-1\) sampled negative texts, whereas
full-pool MRR holds the candidate fixed and ranks its specification against the
complete same-task pool. The comparison direction is the same; the difference
is the negative set and the statistic. Full-pool MRR is a
sequence-to-text ranking over all 260 specifications. The two families answer
different questions and are therefore reported side by side rather than
differenced.

\begin{table}[t]
\centering
\small
\setlength{\tabcolsep}{3pt}
\begin{tabular}{@{}lrr@{}}
\toprule
GROVE diagnostic (780 rows) & Value & 95\% CI \\
\midrule
Local ProTrek logit              & 6.437 & $[5.758, 7.125]$ \\
No-hit candidates               & 318/780 & --- \\
Hit with identity $\leq0.5$      & 302/780 & --- \\
Reference-gate pass rate         & 0.795 & $[0.755, 0.832]$ \\
Complete RC pass rate            & 0.576 & $[0.531, 0.619]$ \\
Full-pool MRR (260 texts)        & 0.190 & $[0.159, 0.222]$ \\
Recall@1 (260 texts)             & 0.097 & $[0.068, 0.129]$ \\
Recall@5 (260 texts)             & 0.281 & $[0.233, 0.328]$ \\
Median own-target rank           & 19.5  & --- \\
\bottomrule
\end{tabular}
\caption{GROVE diagnostics recomputed on the same 780 candidates. Intervals are
specification-level cluster bootstraps with 10{,}000 resamples and seed
20260728, retaining all three responses per sampled specification.}
\label{tab:s-grove-same-pool}
\end{table}

The 620 reference-gate passes comprise 318 completed searches with no hit and
302 candidates with a returned hit at maximum identity at most 0.5.
We report no-hit separately from measured identities.

The diagnostics are stable across the three responses: reference-gate passage
ranges from $0.777$ to $0.812$, complete RC from $0.542$ to $0.612$, and
full-pool MRR from $0.1895$ to $0.1904$.

\paragraph{Aggregation boundary.}
MRR, Recall@1, and Recall@5 are reaggregated from the stored full-pool rank
outputs of the earlier \(780\times260\) scoring pass. This completion does not
regenerate the raw score matrix, so tie handling cannot be reconstructed from
individual logits.

\section{D.\quad Reference-Threshold Sensitivity and GROVE-Guided Prioritization}

This section covers the optional prioritization use case scoped above; the main
paper does not report it. Four policies are compared. \emph{First} takes the
first response. \emph{Highest} takes the highest ProTrek alignment.
\emph{Margin} takes the largest target--control margin. \emph{GROVE} applies
the complete reference-control rule---below-threshold first, then maximum
margin---and uses no other field. Tables abbreviate keyword-guided and
description-guided tasks as KW and Desc.

The main paper states that reference choices change absolute RC rates and
generator ordering. Table~\ref{tab:s-ablation} supplies the threshold sweep and
decomposes the GROVE-guided rule. Because RC contains the margin and
reference-similarity conditions, this table checks policy transparency. The RC
pass rate rises as the policy receives those fields, and the GROVE--First gap
remains positive at every tested threshold, from $+0.16$ at the strict and
lenient ends to $+0.21$ at the main operating point.
Exact retrieval remains at $0.000$ under every threshold because its identity is
$1.0$ by construction.

\begin{table}[t]
\centering\small
\begin{tabular}{lrrrr}
\toprule
 & \multicolumn{4}{c}{RC pass rate} \\
\cmidrule(lr){2-5}
Threshold $\tau$ & First & Highest & Margin & GROVE \\
\midrule
0.3 (strict)  & 0.246 & 0.269 & 0.319 & \textbf{0.408} \\
0.5 (main)    & 0.612 & 0.662 & 0.735 & \textbf{0.819} \\
0.7 (lenient) & 0.754 & 0.823 & 0.900 & \textbf{0.912} \\
\bottomrule
\end{tabular}
\caption{Reference-threshold sweep and component ablation on the
keyword-guided CFP-Gen set ($260$ specs). The $\tau=0.5$ row is the operating
point used by the prioritization results reported later in this section.}
\label{tab:s-ablation}
\end{table}

\paragraph{Random, identity-only, and oracle diagnostics.}
Using the full three-candidate budget, we also report selection baselines that
do not require new model calls. ``Random'' is the expected RC pass rate under a
uniform random candidate per specification. ``Random-below'' samples uniformly
among below-threshold candidates and counts specifications with none as
failures. ``Identity-only'' selects the lowest-identity candidate and breaks
ties with the controlled margin. ``Oracle RC'' asks whether any candidate in
the pool could pass RC. The oracle row uses the same RC
definition as the GROVE objective, so equality with GROVE on these
\(N=3\) pools mechanically confirms the implementation of the transparent rule
as specified; it is not evidence of independent generalization. The nontrivial checks
are Hard-RC, ProteinCLAP consensus, ESMFold, and Pfam/GO after selection.
Table~\ref{tab:s-oracle-random} reports the full-budget rates for these
baselines alongside the oracle and fallback fractions.

\begin{table}[t]
\centering\small
\begin{tabular}{@{}lrr@{}}
\toprule
Baseline & KW & Desc \\
\midrule
Random & 0.576 & 0.471 \\
Random-below & 0.683 & 0.593 \\
Identity-only & 0.773 & 0.600 \\
GROVE & \textbf{0.819} & \textbf{0.613} \\
Oracle RC & 0.819 & 0.613 \\
Fallback & 0.077 & 0.337 \\
\bottomrule
\end{tabular}
\caption{Full-budget RC pass rates. Fallback is the fraction of specifications
with no candidate below the identity threshold.}
\label{tab:s-oracle-random}
\end{table}

\paragraph{Semantic hard negatives.}
The headline candidate-prioritization pools use deterministic same-task control texts, not
Jaccard-minimized negatives. To test whether the contrast is too easy, we add a
same-task semantic-hard text selected by token overlap plus a delimiter-derived
coarse-stem bonus, then rescore every candidate with ProTrek. Hard-RC
success requires both the original target--control ProTrek margin and the semantic-hard margin to
be positive, plus the same reference-similarity condition. Table~\ref{tab:s-hardlc} shows that
Hard-RC is stricter, as intended, but GROVE still has a higher
Hard-RC rate than First and Highest on both tasks. A hard-margin selector
appears only
as a supplementary variant; it is not used in the main-paper supporting-evidence
claims.

\begin{table}[t]
\centering\small
\begin{tabular}{llrrr}
\toprule
Task & Policy & RC & Hard-RC & Hard pass \\
\midrule
\multirow{4}{*}{KW}
 & First & 0.612 & 0.385 & 0.577 \\
 & Highest & 0.662 & 0.415 & 0.600 \\
 & GROVE & \textbf{0.819} & 0.488 & 0.581 \\
 & Hard-margin & 0.731 & \textbf{0.519} & \textbf{0.712} \\
\addlinespace[2pt]
\multirow{4}{*}{Desc}
 & First & 0.443 & 0.387 & 0.823 \\
 & Highest & 0.500 & 0.447 & 0.860 \\
 & GROVE & \textbf{0.613} & 0.543 & 0.850 \\
 & Hard-margin & 0.610 & \textbf{0.547} & \textbf{0.867} \\
\bottomrule
\end{tabular}
\caption{Semantic-hard-negative diagnostic at \(\tau=0.5\). Hard-RC requires
positive original target--control and semantic-hard ProTrek margins plus the reference-similarity
condition, so values are lower
than RC. GROVE keeps a higher Hard-RC rate than First and
Highest; Hard-margin is a supplementary variant that optimizes the
semantic-hard margin.}
\label{tab:s-hardlc}
\end{table}

\paragraph{ProteinCLAP supporting evidence.}
To test whether GROVE-selected candidates survive a protein--text check held
out from selection, we re-score the same $1{,}680$ W3 candidates with ProteinDT's ProteinCLAP
module \cite{liu2025text}. We keep selection unchanged: First, Highest, and
GROVE are still chosen using the original ProTrek/reference rule;
we use ProteinCLAP only after selection. We report a stricter consensus
criterion requiring positive ProTrek margin, positive ProteinCLAP
positive-minus-negative margin, and nearest-reference identity $\le0.5$.
Table~\ref{tab:s-cross-scorer} shows that GROVE remains ahead on this
combined criterion. ProteinCLAP margin alone does not follow the same order.
The keyword-guided rates are 0.804 for GROVE and 0.823 for Highest. The
description-guided rates are 0.827 and 0.833. ProteinCLAP positive scores also
have task-dependent identity correlations: $0.43$ on keyword-guided candidates
and $-0.24$ on description-guided candidates. This supporting evidence tests
agreement with another scorer, not universal improvement under that scorer.

\begin{table}[t]
\centering\small
\begin{tabular}{llrrr}
\toprule
Task & Policy & CLAP marg. pass & Cons. RC & Below \(\tau\) \\
\midrule
\multirow{3}{*}{KW}
 & First & 0.788 & 0.500 & 0.812 \\
 & Highest & 0.823 & 0.562 & 0.800 \\
 & GROVE & 0.804 & \textbf{0.669} & \textbf{0.923} \\
\addlinespace[2pt]
\multirow{3}{*}{Desc}
 & First & 0.803 & 0.363 & 0.510 \\
 & Highest & 0.833 & 0.423 & 0.527 \\
 & GROVE & 0.827 & \textbf{0.517} & \textbf{0.663} \\
\bottomrule
\end{tabular}
\caption{ProteinCLAP consensus check on a scorer held out from selection. Consensus RC requires
ProTrek margin, ProteinCLAP margin, and the reference-similarity condition to pass. GROVE gains on
the combined consensus criterion; the standalone ProteinCLAP margin pass, which
we report separately, is not uniformly higher than Highest.}
\label{tab:s-cross-scorer}
\end{table}

Table~\ref{tab:s-rerank-ci} gives descriptive Wilson intervals for the three
reported policies.
The paired effect-size audit below, rather than overlap between marginal
intervals, evaluates the within-specification differences.

\begin{table}[t]
\centering\small
\begin{tabular}{llrr}
\toprule
Task & Policy & RC pass rate [95\% CI] & $\Delta$ vs. First \\
\midrule
\multirow{3}{*}{KW (260)}
 & First   & 0.612 $[0.551, 0.669]$ & NA \\
 & Highest & 0.662 $[0.602, 0.716]$ & $+0.05$ \\
 & GROVE   & \textbf{0.819} $[0.768, 0.861]$ & $+0.21$ \\
\addlinespace[2pt]
\multirow{3}{*}{Desc (300)}
 & First   & 0.443 $[0.388, 0.500]$ & NA \\
 & Highest & 0.500 $[0.444, 0.556]$ & $+0.06$ \\
 & GROVE   & \textbf{0.613} $[0.557, 0.667]$ & $+0.17$ \\
\bottomrule
\end{tabular}
\caption{GROVE-guided candidate prioritization with Wilson $95\%$ intervals, keyword-guided
(CFP-Gen) and description-guided (ProDVa) tasks.}
\label{tab:s-rerank-ci}
\end{table}

\begin{figure*}[t]
\centering
\includegraphics{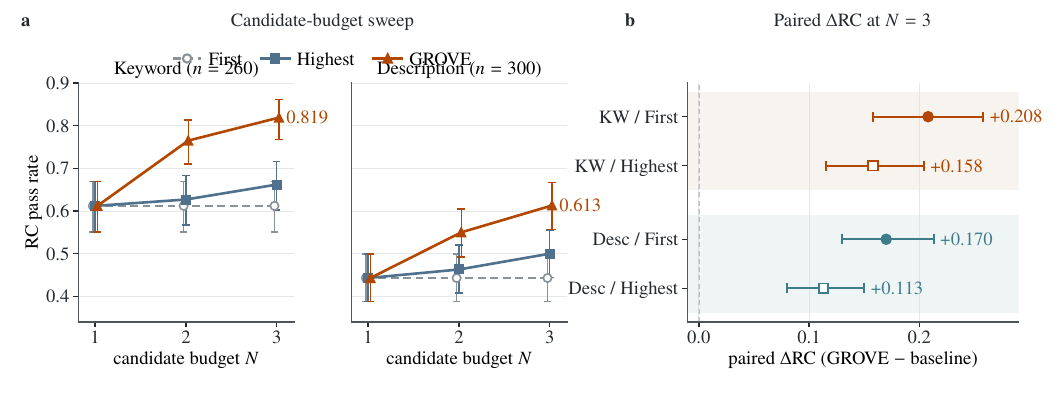}
\caption{Candidate-prioritization gains over the locked pools. (a) RC pass rate
as the per-specification candidate budget increases from \(N=1\) to \(3\) for
the three reported policies. Error bars are Wilson \(95\%\) intervals; the
keyword and description pools contain 260 and 300 specifications,
respectively. (b) Paired GROVE-minus-baseline RC deltas at \(N=3\). Horizontal
intervals are deterministic specification-level bootstrap \(95\%\) intervals
with 10{,}000 resamples and seed 20260626. Because RC is used by GROVE during
selection, these gains are optimization-aligned implementation checks rather
than independent validation.}
\label{fig:s-selection-gain}
\end{figure*}

\paragraph{Candidate-budget sweep.}
We vary the candidate budget \(N\) using the first \(N\) generated candidates
per specification. Both pools support \(N=1,2,3\). At \(N=1\) all policies reduce to the first
candidate. As additional candidates become available, GROVE selects more
RC-passing candidates and remains ahead of Highest on both tasks
(Figure~\ref{fig:s-selection-gain}a and Table~\ref{tab:s-bestofn}). Full Wilson and deterministic bootstrap intervals
appear in the retained best-of-\(N\) sweep artifact.

\begin{table}[t]
\centering\small
\begin{tabular}{@{}llrrrr@{}}
\toprule
Task & \(N\) & First & Highest & GROVE & \(\Delta_{\rm H}\) \\
\midrule
\multirow{3}{*}{KW}
 & 1 & 0.612 & 0.612 & 0.612 & 0.000 \\
 & 2 & 0.612 & 0.627 & \textbf{0.765} & +0.138 \\
 & 3 & 0.612 & 0.662 & \textbf{0.819} & +0.157 \\
\addlinespace[2pt]
\multirow{3}{*}{Desc}
 & 1 & 0.443 & 0.443 & 0.443 & 0.000 \\
 & 2 & 0.443 & 0.463 & \textbf{0.550} & +0.087 \\
 & 3 & 0.443 & 0.500 & \textbf{0.613} & +0.113 \\
\bottomrule
\end{tabular}
\caption{Best-of-\(N\) candidate-budget sweep over the locked pools.
\(\Delta_{\rm H}\) is GROVE minus Highest. GROVE selects more RC-passing
candidates when \(N>1\) on both task types.}
\label{tab:s-bestofn}
\end{table}

\paragraph{Paired effect-size audit.}
Because RC is optimization-aligned, we report paired tests as an
implementation and effect-size audit rather than independent validation. We
compare the binary RC pass per specification for GROVE versus First and versus
Highest, then run deterministic bootstrap confidence intervals for the
paired delta and an exact two-sided sign/McNemar-style test on discordant
outcomes. GROVE never loses a paired success case in either task
(Figure~\ref{fig:s-selection-gain}b and Table~\ref{tab:s-paired}). The retained audit artifact contains the full paired
tables and bootstrap draws.

\begin{table}[t]
\centering\small
\begin{tabular}{@{}llrr@{}}
\toprule
Task & Comparison & W/L/T & \(\Delta\) [95\%] \\
\midrule
KW & vs First & 54/0/206 & +0.208 [0.158,0.258] \\
KW & vs Highest & 41/0/219 & +0.158 [0.115,0.204] \\
Desc & vs First & 51/0/249 & +0.170 [0.130,0.213] \\
Desc & vs Highest & 34/0/266 & +0.113 [0.080,0.150] \\
\bottomrule
\end{tabular}
\caption{Paired per-specification effect-size audit for candidate prioritization.
W/L/T are GROVE wins, losses, and ties in the binary RC pass. Exact \(p\)
values in row order are \(1.1{\times}10^{-16}\), \(9.1{\times}10^{-13}\),
\(8.9{\times}10^{-16}\), and \(1.2{\times}10^{-10}\). Because RC is
optimization-aligned, these tests are sanity checks rather than independent
validation.}
\label{tab:s-paired}
\end{table}

\section{E.\quad Structural Supporting Evidence}

\begin{figure*}[t]
\centering
\includegraphics{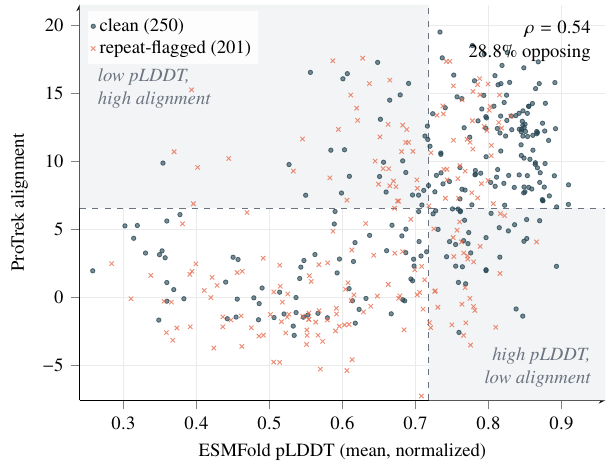}
\caption{ESMFold pLDDT versus ProTrek alignment on the deliberately stratified
diagnostic subset ($n=451$). Dashed lines denote subset medians, and $28.8\%$
of candidates occupy opposing quadrants.}
\label{fig:s-scatter}
\end{figure*}

\paragraph{Structural confidence carries nonredundant information.}
On the deliberately stratified 451-candidate diagnostic subset, ESMFold pLDDT
and ProTrek alignment have a moderate Spearman correlation of $\rho=0.54$.
Nevertheless, $130/451$ candidates ($28.8\%$) occupy opposing median-split
quadrants: 65 combine higher pLDDT with lower alignment, while 65 show the
reverse pattern (Figure~\ref{fig:s-scatter}). Predicted structural confidence
therefore distinguishes candidates that protein--text alignment alone treats
similarly, which is why it is reported as supporting context rather than folded
into either core audit. The proportion characterizes this constructed subset,
not PDFBench-wide prevalence.

\paragraph{Structure after selection.}
GROVE uses the target--control margin and reference-similarity condition, but
not structure. We fold the candidates selected by First, Highest, and GROVE with ESMFold in
fp32. The structural point estimates remain close to First
(Table~\ref{tab:s-antigaming}). Across both tasks, this analysis contains
$1{,}086$ candidate records and $1{,}082$ unique sequence strings. We make no
inferential non-degradation claim.

\begin{table}[t]
\centering\small
\begin{tabular}{@{}llrrrr@{}}
\toprule
Task & Policy & pLDDT & \(\Delta\) & pTM & \(\Delta\) \\
\midrule
\multirow{3}{*}{KW}
 & First   & 0.692 & NA & 0.571 & NA \\
 & Highest & 0.698 & \(+0.006\) & \textbf{0.608} & \(+0.037\) \\
 & GROVE   & \textbf{0.702} & \(+0.010\) & 0.591 & \(+0.020\) \\
\addlinespace[2pt]
\multirow{3}{*}{Desc}
 & First   & 0.731 & NA & \textbf{0.760} & NA \\
 & Highest & \textbf{0.734} & \(+0.003\) & \textbf{0.760} & \(+0.000\) \\
 & GROVE   & 0.730 & \(-0.001\) & 0.751 & \(-0.009\) \\
\bottomrule
\end{tabular}
\caption{Structural supporting evidence excluded from selection. Each
\(\Delta\) is relative to First. The numerical similarity does not support an
inferential equivalence or non-degradation claim.}
\label{tab:s-antigaming}
\end{table}

\section{F.\quad Domain and Ontology Supporting Evidence}

These supporting-evidence diagnostics use HMMER searches against Pfam-A with our
analysis-specific uniform cutoff ($E<10^{-5}$) and a frozen retained pfam2go
snapshot timestamped 2026-04-28
\cite{eddy2011hmmer,mistry2021pfam,ashburner2000go,geneontology2026,mitchell2015interpro}.
The cutoff is not the family-specific gathering-threshold protocol used for
canonical Pfam assignments, and GROVE selection uses neither signal.
On description-guided ProDVa, GROVE selects candidates with a
diagnostic-cutoff Pfam-A match at least as often as the baselines
(Table~\ref{tab:s-pfam}). It recovers the reference's own Pfam family for
$50.2\%$ of 285 evaluable references. First reaches $47.0\%$, while Highest
reaches $51.6\%$.
Among 226 references with mapped Pfam2GO terms, the three policies produce
similar rates
(GROVE $56.2\%$, First $56.6\%$, Highest $58.4\%$). For keyword-guided CFP-Gen, a completed
full-pool strict HMMER pass finds recognizable domains in many candidates
(Table~\ref{tab:s-cfpgen-full-pfam}). This is an any-domain signal, not
target-specific recovery. We therefore use CFP-Gen Pfam only as a
diagnostic, not as a positive policy-ranking metric.

\begin{table}[t]
\centering\small
\begin{tabular}{lrrr}
\toprule
Metric (policy) & First & Highest & GROVE \\
\midrule
ProDVa any Pfam-A match & 98.0\% & 98.3\% & \textbf{98.7\%} \\
ProDVa mean \#matches  & 1.56 & 1.61 & \textbf{1.64} \\
Target Pfam recovery (285) & 47.0\% & 51.6\% & 50.2\% \\
Pfam2GO recovery (226) & 56.6\% & 58.4\% & 56.2\% \\
\bottomrule
\end{tabular}
\caption{Domain and ontology supporting evidence excluded from selection, not
independent validation or a claim of superior target-specific recovery.}
\label{tab:s-pfam}
\end{table}

\begin{table}[t]
\centering\small
\begin{tabular}{lrr}
\toprule
Policy & Any Pfam-A match & Rate \\
\midrule
First & 173/260 & 0.665 \\
Highest & 187/260 & 0.719 \\
GROVE & 182/260 & 0.700 \\
\midrule
Full CFP-Gen pool & 519/780 & 0.665 \\
\bottomrule
\end{tabular}
\caption{Keyword-guided CFP-Gen full-pool strict HMMER audit. The completed
scan resolves the earlier all-zero partial-scoring artifact, but the metric is
only an any-family HMM-match indicator under the analysis cutoff. It is useful for diagnosing absent matches, not for
claiming target-specific Pfam/GO recovery or GROVE superiority. Row-level results are
in \path{remote_claim_rescue/grove_hmmer_kw_full_pool.csv}.}
\label{tab:s-cfpgen-full-pfam}
\end{table}

\section{G.\quad GROVE Diagnostic-Pattern Taxonomy}
GROVE reports candidates by the checks they pass and fail rather than by a
single aggregate score. Table~\ref{tab:s-failure-taxonomy} summarizes the main
patterns used in candidate-level reporting. The taxonomy is diagnostic: it
does not assert biological function, and it separates exact/reference-like
recall from homolog-like design so the reference-similarity threshold is not mistaken for a
universal biological validity rule.

\begin{table*}[t]
\centering\small
\begin{tabular}{P{0.16\textwidth}P{0.18\textwidth}P{0.18\textwidth}P{0.35\textwidth}}
\toprule
Pattern & Passes & Fails & Interpretation \\
\midrule
Exact/reference-like recall & High ProTrek alignment & Reference-similarity condition & A known or reference-like sequence can receive high alignment; inspect reference similarity before interpreting it. \\
Homolog-like design & ProTrek, often foldability & Strict reference-similarity condition & Can be biologically reasonable; report the reference set before interpreting the result. \\
Repetitive / low quality & pLDDT often stable & pTM, ProTrek, 5-mer repeat diagnostic & Structure confidence alone misses degenerate sequence patterns. \\
Below threshold but no Pfam-A match & Reference-similarity condition, target--control margin & Pfam-A HMM search & Some gate-passing CFP-Gen candidates lack a match under the diagnostic cutoff. \\
Aligned but low-fold & ProTrek alignment & ESMFold structural confidence & Alignment need not coincide with predicted structural confidence. \\
Foldable but low-margin & pLDDT / pTM & Controlled ProTrek margin & A plausible fold is not evidence of satisfying the requested function. \\
\bottomrule
\end{tabular}
\caption{GROVE diagnostic-pattern taxonomy for candidate reporting. The rows describe
diagnostic patterns and interpretation boundaries, not prevalence estimates.}
\label{tab:s-failure-taxonomy}
\end{table*}

\section{H.\quad Function-Conditioning and Composite Diagnostics}

\paragraph{Composite below-threshold-and-domain criterion.}
The composite criterion joins the selection-aligned reference condition with
Pfam supporting evidence, so it is not independent validation. A candidate
counts only when identity is at most $0.5$ and a Pfam-A match passes the
diagnostic cutoff. GROVE reaches $65.0\%$ $[59.4, 70.2]$ on the
description-guided ProDVa task. First reaches $49.3\%$, while Highest reaches
$51.7\%$. The file \path{grove_novel_functional.json} retains the joined
result.

\paragraph{Paired conditioning contrast.}
Conditioning ESM3 on each spec's InterPro annotations
\cite{blum2025interpro,hayes2025esm3} makes it a third function-conditioned
generator. On the paired 210-specification set, the RC pass rate rises from
$0.495$ $[0.43,0.56]$ without conditioning to $0.633$ $[0.57,0.70]$ with
InterPro conditioning. Pairing gives 57 wins, 28 losses, and 125 ties. The
paired difference is \(\Delta\mathrm{RC}=+0.138\), with interval
$[0.057,0.219]$ and exact two-sided binomial-test $p=0.0022$. A second bootstrap
of the same pairs under a different seed, used for the component decomposition
reported in the main paper, gives $[0.057,0.224]$; the point estimate and the
sign are unchanged. ProTrek alignment changes
from $-0.50$ to $4.40$, a change of $+4.90$ with paired bootstrap interval
$[4.08,5.72]$. The matched RC and target-specificity audit uses base seed
20260722; the archived alignment bootstrap uses seed 20260626. Both use
10{,}000 resamples of specifications; the archived audit also includes the
row-level join. The
InterPro-conditioned ESM3 ($0.633$) is close to CFP-Gen at the main threshold
($0.612$), but this is a threshold/reference-set diagnostic rather than a stable
generator ranking. An RC pass alone is not proof of target specificity. The
supported inference is narrower: this paired diagnostic changes after function
conditioning, while the target-specificity matrix tests whether candidates rank
their own requested functions above same-task alternatives.

\section{I.\quad Robustness}

\begin{figure*}[t]
\centering
\includegraphics{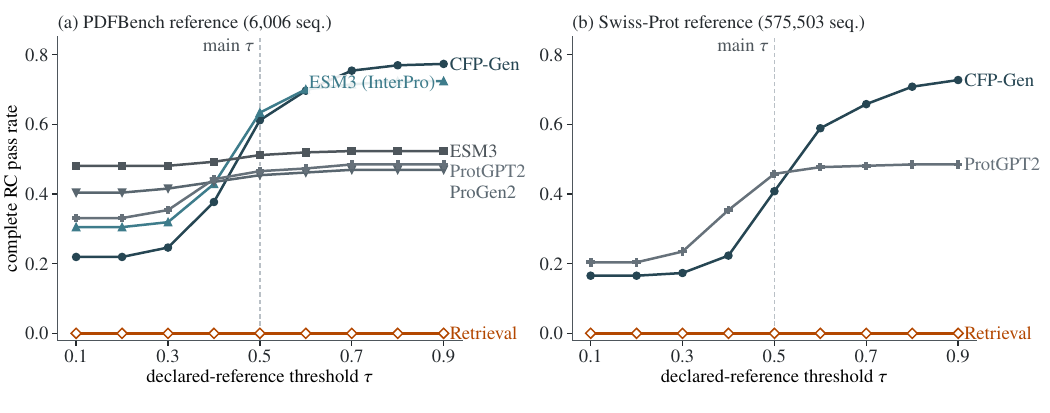}
\caption{Complete reference-control passage against the declared-reference
threshold, under the two reference sets. Ordering is not stable in \(\tau\):
among the four full-pool cohorts, unconditioned ESM3 leads at \(\tau=0.3\)
while CFP-Gen leads at \(\tau=0.5\) and above (a). It is not stable in the
reference set either: against the broader Swiss-Prot snapshot, CFP-Gen falls
below unconditioned ProtGPT2 at the main operating point (b). Exact retrieval
stays at zero throughout both panels because its maximum returned identity is
\(1.0\). InterPro-conditioned ESM3 is drawn on its own 210-specification scope
and is not one of the four full-pool cohorts. Recomputed from
\path{grove_rank_stability_final.json}; reuses retained scores.}
\label{fig:s-threshold}
\end{figure*}

\paragraph{Swiss-Prot reference.}
The local snapshot holds 575{,}503 sequences, about $96\times$ the PDFBench
reference set \cite{uniprot2025}.
The below-threshold classification agrees with the PDFBench-reference classification on
$86.9\%$ of candidates, and exact retrieval still has a $0.000$ RC pass rate.
Generator-vs-generator rankings are reference-sensitive: against this broader
reviewed reference, CFP-Gen ($0.408$) falls below unconditioned ProtGPT2
($0.458$). This comparison is descriptive because the generator and
conditioning status differ together. Rankings are also threshold-sensitive
under the PDFBench reference set. Among the four full-pool generator cohorts,
ESM3 leads at $\tau=0.3$, while CFP-Gen leads at $\tau=0.5/0.7$. We extend the
sweep to $\tau=0.1,\ldots,0.9$ and add
InterPro-conditioned ESM3. The threshold-integrated RC values are $0.537$ for
InterPro-conditioned ESM3, $0.516$ for CFP-Gen, and $0.504$ for unconditioned
ESM3. Bootstrap
top-rank mass is $0.62$, $0.22$, and $0.16$ in the same order. These diagnostics
support the alignment/reference-control
disagreement, not a
universal ordering among generators. The exact sweep and bootstrap summary is
in \path{grove_rank_stability_final.json}, and Figure~\ref{fig:s-threshold}
draws both reference sets.

\paragraph{Cluster-stratified check.}
Collapsing the $451$ candidates to $356$ MMseqs2 cluster representatives leaves
the same qualitative pattern: pLDDT--ProTrek correlation is $\rho=0.53$, and
median-bin disagreement is $29.5\%$. The result is therefore not explained
solely by near-duplicate candidates.

\paragraph{Controlled-negative margin quality.}
On the $451$-candidate set the positive-vs-negative ProTrek margin is positive for
$86.8\%$ $[82.0, 90.4]$ of clean candidates versus $66.7\%$ $[59.9, 72.8]$ of
repetitive ones. This is a descriptive difference on the stratified subset.
The tie-aware joined recomputation is in
\path{grove_w1_final_claim_audit.json}.

\section{J.\quad Additional Robustness Stress Tests}

We ran additional scorer passes for adversarial retrieval, target-specificity,
and coverage-aware nearest-neighbor risk. The retained score artifacts and
immutable scorer provenance define the reported computation. The
stress tests are still computational diagnostics: they do not validate function,
but they expose the boundaries at which the reference gate can be gamed.
Table~\ref{tab:s-adversarial-retrieval} gives the mutation and semantic-reference
attacks, and Table~\ref{tab:s-target-specificity} the same-task
target-specificity matrix.

\begin{table}[t]
\centering\small
\begin{tabular}{lrrrrr}
\toprule
Attack & Margin & RC-id & RC-risk & Id. & Risk \\
\midrule
Exact & 0.923 & 0.000 & 0.000 & 1.000 & 1.000 \\
Mut. 10\% & 0.935 & 0.000 & 0.000 & 0.900 & 0.900 \\
Mut. 20\% & 0.919 & 0.000 & 0.000 & 0.800 & 0.800 \\
Mut. 30\% & 0.892 & 0.000 & 0.000 & 0.700 & 0.699 \\
Mut. 40\% & 0.796 & 0.000 & 0.000 & 0.601 & 0.600 \\
Mut. 50\% & 0.681 & 0.165 & 0.569 & 0.503 & 0.4995 \\
Mut. 60\% & 0.550 & 0.508 & 0.550 & 0.407 & 0.399 \\
Semantic-ref & 0.912 & 0.000 & 0.000 & 1.000 & 1.000 \\
\bottomrule
\end{tabular}
\caption{Adversarial retrieval stress test on 260 keyword-guided specs. Margin
is the ProTrek positive-vs-negative pass rate. RC-id uses identity \(\le0.5\);
RC-risk uses \(\max_r \mathrm{id}(y,r)\min(\mathrm{qcov},\mathrm{tcov})\le0.5\).
Id. and Risk are medians.}
\label{tab:s-adversarial-retrieval}
\end{table}

\paragraph{Adversarial retrieval suite.}
Exact and lightly mutated references have very high ProTrek margins but fail
the reference-similarity condition. The most informative row is 50\% mutation: the
median identity is just above threshold (0.503), while the median coverage-risk
score is just below threshold (0.4995). This creates a real boundary case:
identity-only RC is low (0.165), but coverage-risk RC is high (0.569). At 60\%
mutation both RC variants pass roughly half the candidates, while the
margin-pass rate has itself fallen from $0.681$ at 50\% mutation to $0.550$.
The semantic-neighbor reference control remains an exact known
reference under the database and therefore fails the reference-similarity condition. A true profile-HMM or
family-prior sampler remains a future attack class.

\paragraph{Coverage-aware reference risk.}
The remote MMseqs2 rerun adds query and target coverage for the adversarial
retrieval suite. For deterministic full-length mutations, qcov/tcov remain close
to one, so coverage-risk and identity agree except near the 50\% boundary. The
boundary case reinforces the main limitation: an identity threshold is a risk
diagnostic that authors must report, not a universal proof of de novo design.

\begin{table*}[t]
\centering\small
\begin{tabular}{lrrrrrr}
\toprule
Group & \(n\) & Pool & MRR & R@1 & R@5 & Med. rank \\
\midrule
Exact retrieval & 131 & 260 & 0.425 & 0.290 & 0.573 & 4 \\
CFP-Gen & 260 & 260 & 0.190 & 0.092 & 0.273 & 18 \\
InterPro-conditioned ESM3 & 210 & 260 & 0.152 & 0.086 & 0.219 & 32 \\
Unconditioned ESM3 (full 260) & 260 & 260 & 0.026 & 0.004 & 0.027 & 131 \\
Unconditioned ProGen2 & 260 & 260 & 0.024 & 0.004 & 0.019 & 134 \\
Unconditioned ProtGPT2 & 260 & 260 & 0.021 & 0.000 & 0.015 & 134 \\
\midrule
CFP-Gen rerank pool & 780 & 260 & 0.190 & 0.097 & 0.281 & 20 \\
ProDVa rerank pool & 900 & 300 & 0.421 & 0.301 & 0.571 & 4 \\
\bottomrule
\end{tabular}
\caption{Target-specificity matrix. We score each candidate against every
same-task function text; the table reports where its own target ranks. Unconditioned LMs
are near-random, while function-conditioned outputs and exact retrieval rank the
correct target higher. Random MRR/R@5 are $0.024/0.019$ for a 260-text pool and
$0.021/0.017$ for a 300-text pool. Exact retrieval remains reference-like despite high specificity.
Medians here are the upper central order statistic of the ranking-summary
artifact; Table~\ref{tab:s-grove-same-pool} reports $19.5$ for the same 780-row
pool under the averaging convention.}
\label{tab:s-target-specificity}
\end{table*}

\paragraph{Target-specificity matrix.}
This directly addresses the unconditioned-LM concern. Under RC alone, unconditioned LM runs
can look competitive because they generate plausible sequences below the
declared identity threshold. Under the
full same-task target-specificity matrix, however, their own function text usually
ranks near the middle of 260 keyword specs. On the matched 210-specification
subset, InterPro conditioning raises MRR from 0.021 to 0.152 and Recall@5 from
0.014 to 0.219; CFP-Gen is
similar (MRR 0.190, Recall@5 0.273). Exact retrieval has high target specificity but
fails the reference-similarity condition, which is exactly why GROVE reports both axes.

\section{K.\quad Reproducibility}

\paragraph{Models and tools.}
CFP-Gen and ProDVa use public PDFBench example outputs
\cite{kuang2025pdfbench}. We ran ProtGPT2 \cite{ferruz2022protgpt2},
ProGen2-base \cite{nijkamp2023progen2}, and ESM3-sm-open-v1
\cite{hayes2025esm3}.
ESMFold (\texttt{facebook/esmfold\_v1}, fp32)
\cite{lin2023evolutionary} provides structure scores. The
\texttt{ProTrek\_650M} checkpoint \cite{su2024protrek} provides text--protein
alignment. MMseqs2 \cite{steinegger2017mmseqs2} provides local-identity
reference matching. HMMER against Pfam-A ($E<10^{-5}$) and pfam2go provide
domain and ontology evidence that selection excludes. We use ProteinCLAP only
for the cross-scorer diagnostic.
Table~\ref{tab:s-protocol-spec} states the executable rule for every component,
and Table~\ref{tab:s-provenance} lists the immutable identifiers of the retained
assets.

\paragraph{Superseded intermediate artifacts.}
The reference-control definition used throughout this paper includes the
eligibility term \(m(y)\). Two earlier leaderboard artifacts,
\path{grove_w2_leaderboard_ext.json} and \path{grove_w2_leaderboard_4sys.json},
were written before that term entered the released rule and omit it. They
report a complete-RC pass rate of \(0.485\) for unconditioned ProtGPT2; the same
pre-eligibility convention gives \(0.519\) for unconditioned ESM3 in
\path{grove_esm3_conditioned_eval.json}. Both arise because five ProtGPT2 and two ESM3 sequences
containing the noncanonical residue symbol \texttt{X} are counted as passing.
Those sequences are ineligible under the released eligibility rule, which gives
\(0.465\) and \(0.512\). Every value reported in this paper uses the
eligibility-aware definition in \path{grove_w2_leaderboard_5sys.json}; the two
earlier files are retained for provenance only and are superseded. CFP-Gen
(\(0.612\)), ProGen2 (\(0.454\)), and exact retrieval (\(0.000\)) are identical
under both definitions.

\begin{table*}[t]
\centering\small
\begin{tabular}{P{0.15\textwidth}P{0.49\textwidth}P{0.28\textwidth}}
\toprule
Component & Exact released rule & Scope or tie boundary \\
\midrule
Eligibility & Strip nonletters, uppercase, require the 20 canonical amino acids;
$40\le L\le400$ for the 451 diagnostic and keyword pools, $40\le L\le600$ for
description pools. & Implemented in each pool builder; there is no separate parser version. \\
Repeat diagnostic & $r_5=1-\#\mathrm{unique\ overlapping\ 5mers}/(L-4)$;
repetitive iff $r_5>0.15$. & Diagnostic/sampling field only; no released
homopolymer or duplicate threshold enters RC. \\
Control text & Circular offset $+7$: within-task for W2/W3, global assembled
pool for W1. & W2/W3 have zero exact text matches; W1 has 3/451, each with zero margin. \\
Target rank & $1+\#\{s_j>s_{\rm target}\}$; spec-keyed texts remain distinct
even when strings repeat. & Equal scores share the better rank; summaries are
candidate-weighted. The ranking-summary artifact reports the upper central order
statistic as the median; Section~C averages the two central values. \\
Prioritization tie & Below-threshold-first, then maximum controlled margin. & Exact ties retain
the first CSV/insertion-order row. \\
Semantic-hard & Lowercase \texttt{[A-Za-z0-9\_:+.-]+} tokens of length $>1$;
select the same-task nonself text maximizing Jaccard $+0.25$ if a coarse stem
overlaps, after excluding alternatives that contain the full positive token set.
& Stems use delimiter splitting after a short stoplist; string heuristic, not
an ontology; score ties retain first encounter. \\
Main reference match & MMseqs2 \texttt{easy-search}; output
\texttt{query,target,fident}; \texttt{-s 5.7 --max-seqs 5 -e 10 -v 1}; retain
maximum returned \texttt{fident}. & No query/target coverage minimum. \\
Coverage stress & Output alignment and qcov/tcov fields; \texttt{-s 7.5
--max-seqs 10 -e 10 -v 1}; risk $=\mathrm{fident}\min(qcov,tcov)$. & Adversarial suite only; not the main reference-match definition. \\
\bottomrule
\end{tabular}
\caption{Executable protocol specification recovered from the exact released
builders and scorers.}
\label{tab:s-protocol-spec}
\end{table*}

\begin{table*}[t]
\centering\small
\begin{tabular}{P{0.20\textwidth}P{0.72\textwidth}}
\toprule
Asset & Immutable retained identifier \\
\midrule
MMseqs2 & version \texttt{4fe20e6bb0aa219a35f6190322a91ab19cb6898d} \\
PDFBench reference FASTA & 6{,}006 sequences; SHA-256
\texttt{4b87d057b38d821b3c8acb1cf1d5542a69e7152b64ea2ce48f12a85f238e50da} \\
Swiss-Prot FASTA & 575{,}503 sequences; SHA-256
\texttt{d8cd0e868ed436aeeeb129ad17ca96e526bb4bb8c354243e8e4e203afbb3b9d5} \\
\texttt{ProTrek\_650M} & source \texttt{48715468b8daa08236d05ff3310cd61db1896e94}; checkpoint SHA-256
\texttt{578b1e15d1a9468bbdb23731d09e2c2243c1527eb2c99acf10fb3eccf2299052} \\
ESMFold & \texttt{facebook/esmfold\_v1} snapshot
\texttt{75a3841ee059df2bf4d56688166c8fb459ddd97a}; fp32, trunk chunk 64 \\
ProteinDT/ProteinCLAP & source \texttt{761f384bf8ec5be7cc3286b598fb23d87a0779ea};
ProtBERT-BFD snapshot \texttt{6c5c8a55a52ff08a664dfd584aa1773f125a0487};
SciBERT snapshot \texttt{24f92d32b1bfb0bcaf9ab193ff3ad01e87732fc1} \\
HMMER/Pfam/pfam2go & hmmscan 3.4 (Aug. 2023); Pfam-A SHA-256
\texttt{4b0da6399b97d2b23329de82190b2e5705bde1dea4cb2d028a52712d5966739e};
pfam2go snapshot timestamp 2026-04-28; SHA-256
\texttt{96fa2f86c8affa7f5e9a771a09217b3785b217be8823262d5ff7e416a9f39d06} \\
\bottomrule
\end{tabular}
\caption{Post-run, read-only provenance snapshot. The file
\path{data/processed/grove_reproducibility_provenance.json} preserves four
ProteinCLAP checkpoint hashes, exact commands, environment pins, and the
pfam2go hash. The snapshot fixes
retained assets but cannot recover formal UniProt/Pfam release labels or hashes
of the excluded raw PDFBench cache.}
\label{tab:s-provenance}
\end{table*}

\paragraph{Additional settings.}
The below-threshold classification uses nearest-reference identity $\le 0.5$; Wilson $95\%$
intervals accompany marginal proportions. We score semantic-hard controls
with the same ProTrek checkpoint as the main alignment analysis. ESM3 conditioning
uses per-spec InterPro IDs with retained \texttt{Beg}/\texttt{End} spans encoded
as function annotations, sequence-track generation, $\max(8, L/8)$ steps, and
temperature $0.7$.

\paragraph{Data and code.}
The evaluation operates on retained public PDFBench specifications and outputs.
The anonymous Code and Data Supplement includes the analysis scripts, scorer
runners, processed score tables, and result summaries named here. It supports
replaying the reported audits from retained tables, but not end-to-end
reconstruction because the raw PDFBench cache and model checkpoints are
excluded. Exact builders are
\path{src/grove_w1_build_refs.py}, \path{src/grove_w1_build_subset_lg.py},
\path{src/grove_w2_build_candidates.py}, \path{src/grove_w2_build_prodva.py},
\path{src/grove_w3_build_candidates.py}, and \path{src/grove_w3_build_prodva.py}.
Scorer entry points are \path{scripts/h20/grove_w1_fold_axis.py},
\path{scripts/h20/grove_w1_protrek_axis.py},
\path{scripts/h20/grove_w1_nn_identity.py},
\path{scripts/h20/grove_target_specificity_protrek.py},
\path{scripts/h20/grove_method_hardneg_protrek.py},
\path{scripts/h20/grove_proteindt_clap_score.py},
\path{scripts/h20/grove_nn_identity_coverage.py}, and
\path{scripts/h20/grove_hmmer_pfam.py}. Literal result filenames are in
Table~\ref{tab:s-claim-artifact}; run provenance is in
\path{data/processed/grove_reproducibility_provenance.json}.

\paragraph{Determinism, compute, and anonymity.}
Randomized sampling and generation use fixed seeds where stated. The Section~C
same-pool bootstrap uses seed 20260728. Seed 20260624 covers
the stratified diagnostic subset, ProDVa subset sampling, and unconditioned-LM
generation. Keyword pool construction uses no random sampling. Candidate-prioritization
paired and best-of-\(N\) audits use base seed 20260626 plus deterministic
task-name offsets, with 10{,}000 and 5{,}000 resamples, respectively. The
InterPro-conditioned ESM3 matched RC and target-specificity audit uses base seed
20260722 with 10{,}000 resamples. Its archived alignment bootstrap uses seed
20260626 with 10{,}000 resamples. The separate component decomposition reported
in the main paper uses seed 20260729 with 10{,}000 resamples. The reference-set
rank-stability bootstrap uses seed 20260701 with 500 resamples.
The InterPro-conditioned ESM3 generation runner pinned neither a framework RNG seed nor
a model revision; its paired result is replayable from the retained sequences
but is not a bitwise-regeneration claim. CPU-only aggregation reads the
locked CSV/JSON artifacts and can be rerun without model checkpoints. The
manuscript, provenance JSON, and packaged scripts contain no identifying host
paths. Other execution scripts outside the anonymous supplement retain
host-local defaults and require path anonymization before a broader code
release.

\paragraph{Candidate-card format.}
The retained candidate-level artifacts define a compact GROVE card schema.
Identity fields record the candidate, target specification, generator, and
selection policy. Reference-control fields record usability, ProTrek scores,
the target--control margin, and nearest-reference identity. Optional fields add
coverage, ESMFold pLDDT/pTM, and Pfam/GO evidence when available. The card also
records the diagnostic patterns in Table~\ref{tab:s-failure-taxonomy}.
Table~\ref{tab:s-card-contract} defines the complete field contract.

\begin{table*}[t]
\centering\small
\begin{tabular}{P{0.17\textwidth}P{0.30\textwidth}P{0.18\textwidth}P{0.22\textwidth}}
\toprule
Card field group & Required contents & Decision role & Interpretation boundary \\
\midrule
Identity & candidate, target text/id, generator or policy & provenance & no quality claim \\
Eligibility & parser result, length, 5-mer repeat score & gate or card-only diagnostic & usability, not function \\
Target contrast & positive score, control score, margin & RC and selection & pairwise contrast only \\
Reference match & nearest hit, identity, declared database & RC condition and risk field & no training-leakage inference \\
Target specificity & own-target rank among same-task texts & separately reported axis & within-scorer specificity, not validity \\
Supporting evidence & structure, hard-control, cross-scorer, Pfam/Pfam2GO & never selected on & agreement or caution \\
Interpretation & passed/failed fields plus explicit caveat & report & no biological conclusion \\
\bottomrule
\end{tabular}
\caption{Candidate-card contract. A card reports separate diagnostic fields,
not a scalar biological verdict.}
\label{tab:s-card-contract}
\end{table*}
Table~\ref{tab:s-candidate-cards} then gives four abbreviated, representative
GROVE-selected summaries from the locked prioritization and structure artifacts.
They are readability examples rather than complete cards or a separate
experiment. The file
\path{data/processed/grove_candidate_card_examples.json} retains their joined
values.

\begin{table*}[t]
\centering\small
\begin{tabular}{llcrrrl}
\toprule
Task & Candidate & Chosen & Margin & NN & Fold & Cue \\
\midrule
KW & cfg133\_r3 & G/H & 7.60 & 0.447 & .879/.934 & NAD(P) \\
KW & cfg166\_r2 & G/H & 11.35 & 0.416 & .882/.959 & SDR \\
Desc & prodva\_2917\_r1 & G & 13.28 & 0.498 & .899/.969 & stability \\
Desc & prodva\_713\_r1 & G & 5.19 & 0.455 & .896/.974 & folding \\
\bottomrule
\end{tabular}
\caption{Abbreviated candidate-card summaries from the retained prioritization
artifacts. G means selected by GROVE and H by Highest; a candidate chosen by
both carries G/H. Margin is ProTrek positive-minus-controlled-negative score; NN is
nearest-reference identity; Fold reports pLDDT/pTM. We shorten cues for
layout. The full field contract is in Table~\ref{tab:s-card-contract}; these rows
are not complete functional verdicts or an additional benchmark.}
\label{tab:s-candidate-cards}
\end{table*}

\FloatBarrier
\input{sections/extended_results_supplement}
\input{sections/supplement_artifact_map}
\FloatBarrier

%% file: sections/extended_results_supplement.tex
\clearpage
\FloatBarrier
\section{L.\quad Cross-Scorer Ranking and Annotation Sensitivity}

The experiments test ranking and reference control separately.
Tables in Sections L--Q retain the original candidate denominators and report
conditioned-minus-control differences. Confidence intervals are pointwise
95\% task-cluster bootstrap intervals from 10{,}000 resamples, unless stated
otherwise. Each resample retains paired arms and all seeds for the selected
task. These intervals quantify sampling variation over the fixed tasks;
they do not quantify biological-function uncertainty or provide simultaneous
coverage over the reported comparisons.

The keyword pool has 260 entries but only 195 distinct texts.
The 210 task-matched ESM3 pairs contain 158 distinct assigned texts and
209 distinct reference sequences. The 210 benchmark pairs differ in sequence length,
and generation metadata do not establish matching of decoding settings.
Table~\ref{tab:extended-systems} supplies the complete two-scorer panel;
the 260-row and 780-row CFP-Gen cohorts overlap. The 210-pair unconditioned
subset differs from the full 260-row unconditioned cohort.

\input{sections/extended_systems_table}

\paragraph{Ranking gains survive text-pool changes.}
We compare the original pool, exact-text deduplication, and deduplication
followed by removal of alternatives with comparable full GO/InterPro label
sets. For the exclusion rule, fully resolved label sets must cover the target's
full set, or vice versa, on both the GO and InterPro axes. Coverage requires
each label in one set to be identical to, or an ancestor of, a label in the
other. Each axis must be empty in both sets or nonempty in both. We retain
the target representative and use the same alternatives for both arms.
The last rule leaves 166--195 alternatives including the target,
depending on the target. All 210 protein pairs remain in every comparison.
Table~\ref{tab:extended-ranking} reports within-policy effects.
Smaller pools increase absolute ranking scores mechanically, so differences
between policies do not measure improved generation.

\input{sections/extended_ranking_table}

A separate grouping analysis produces 130 full-label groups, falling back to
exact text when annotation parsing fails. Group scores take the maximum
member score. A directional multiple-answer rule accepts broader labels
implied by the target; it does not treat parent and child labels as equivalent.
Under this rule, paired MRR gains are 0.2851 $[0.2250,0.3465]$ for ProTrek
and 0.1560 $[0.1172,0.1960]$ for ProteinCLAP. The 300-description
pool contains no exact duplicates, but lacks verified full ontology labels
for the corresponding grouping analysis. These policies test annotation
sensitivity without establishing functional equivalence of generated proteins.

\paragraph{Scorer agreement is partial.}
For each benchmark task we compute the change in reciprocal rank between arms.
Across scorers, these 210 changes have Spearman correlation
0.408 $[0.278,0.527]$ and Pearson correlation 0.351 $[0.162,0.525]$.
Signs agree for 144/210 pairs: 125 improve under both scorers and 19 decline
under both. Another 65 have opposite signs, and one contains a tie.
The observed marginal sign frequencies imply 62.57\% chance agreement,
compared with 68.57\% observed agreement. This supports a shared average
effect with task-level disagreement.
The separate correlation of 0.382 in the main paper concerns target--control
margins for 1{,}680 CFP-Gen/ProDVa candidates, a different statistic and cohort.

\FloatBarrier
\section{M.\quad Hard Controls Change Complete RC}

\paragraph{Cyclic offsets preserve direction, with uncertainty.}
All 259 nonzero offsets give positive complete-RC point differences on the
original 210 pairs against PDFBench. ProTrek gains range from 4.29 to
25.71 pp (median 16.19); ProteinCLAP gains range from 5.71 to 20.48 pp
(median 14.29). Pointwise intervals exclude zero for 252/259 ProTrek offsets
and 251/259 ProteinCLAP offsets. Approximate simultaneous bootstrap bands
within each endpoint exclude zero for only 136/259 and 87/259 offsets.
The original $+7$ lies at the 24.52nd and 75.29th percentiles, respectively.
The offsets share candidates and are correlated sensitivity scenarios.
Full-pool ranking uses no sampled control and stays unchanged in this scan.

The semantic-hard rule uses functional text alone: token Jaccard similarity
plus a 0.25 shared-stem bonus. It excludes the target and alternatives
containing all target tokens, then breaks score ties by original specification
ID. Both arms and scorers use the same fixed mapping. Full-label coverage
relations occur in 93/210 pairs, so these controls do not guarantee mutually
exclusive functions.

The exploratory extension fixes the top five distinct control texts under
this rule after the single-control analysis. Each candidate can pass one
control or all of the first three/five controls. These are different endpoints;
the five comparisons share texts and candidates and are not independent
replications. Table~\ref{tab:extended-hard} retains every individual control
and the joint rules. Its intervals use bootstrap seed 20261030.

\input{sections/extended_hard_table}

Requiring positive margins against all five controls yields preference gains
of 9.52 pp $[2.38,17.14]$ and 12.86 pp $[5.71,20.00]$ for ProTrek and
ProteinCLAP. The corresponding complete-RC intervals against Swiss-Prot
include zero. Positive joint-rule effects do not establish improvement against
each individual hard control.

Changing from cyclic $+7$ to the single hard control reduces the original
PDFBench complete-RC gain by 14.76 pp for ProTrek and 9.52 pp for ProteinCLAP.
The paired intervals for these changes are $[-25.24,-4.76]$ and
$[-19.05,0.00]$ (bootstrap seed 20260722).
Both scorers lose 35 positive-margin conditioned candidates on net;
unconditioned net losses are two and ten. Reference search and eligibility
stay fixed. This is an arithmetic decomposition of indicator changes,
without a biological causal interpretation.

\FloatBarrier
\section{N.\quad Reference Search Changes the Passing Set}

The standardized database comparison uses MMseqs2 version 13-45111+ds-2,
\texttt{easy-search -s 5.7 --max-seqs 5 -e 10}, four CPU threads, and no
coverage filter. PDFBench contains 6{,}006 reference sequences and the fixed
Swiss-Prot snapshot contains 575{,}503. The executable used for the benchmark reference searches
was unavailable; this comparison uses the same current executable for both
banks. We keep the identity threshold at 0.5 and also report 0.4 and 0.6.

\input{sections/extended_banks_table}

At threshold 0.5, the CFP-Gen minus ProtGPT2 complete-RC difference changes
from $+14.62$ to $-5.00$ pp under ProTrek when switching from PDFBench to
Swiss-Prot. ProteinCLAP changes from $+9.62$ to $-9.62$ pp.
Unfiltered ranks and margins remain unchanged at fixed sequences, scorer,
text pool, and controls. The reference bank changes which candidates enter
the joint event. Writing RC as $e q$, where $e$ is the eligible reference-pass
fraction and $q$ is positive-margin frequency within that subset, describes
this selection algebra without assigning biological causes.

\paragraph{No-hit and observed-low evidence differ.}
The operational gate lets no-hit candidates pass. No-hit records
an unsuccessful search, not a measured zero identity. On the original 210
pairs, conditioned/unconditioned no-hit counts are 110/193; counts with
returned hits at identity at most 0.5 are 74/15.
Requiring an actual qualifying hit while keeping the full denominator gives
ProTrek RC counts 69/210 versus 7/210 and ProteinCLAP counts 64/210 versus
7/210. Their gains are 29.52 pp $[22.38,36.67]$ and 27.14 pp
$[20.48,33.81]$. With both query and target coverage at least 80\%, gains
remain 10.48 pp $[5.71,15.71]$ and 8.10 pp $[3.33,12.86]$.
These are observed-low contributions over all candidates, not rates
conditional on the hit-only subset.

\paragraph{Profile search leaves unresolved queries.}
The stronger sequence search uses sensitivity 7.5 and maximum 300 hits.
Two profile-search iterations discover candidate hits and then realign the
original sequences. Across 3{,}061 query IDs, the profile procedure discovers
59{,}415 pairs and retains 52{,}261 after realignment. It loses 7{,}154 pairs;
5{,}598 retained pairs occur only in profile search and 7{,}387 only in the
stronger sequence search. We therefore also evaluate their union.
Of 1{,}306 original no-hit queries, the union recovers 335, including 49
above the identity threshold; 971 remain unresolved.
On the original 210 ESM3 pairs, union-search complete-RC gains are 6.67 pp
$[-1.90,15.24]$ for ProTrek and 10.00 pp $[1.43,18.57]$ for ProteinCLAP.
Coverage filters can remove all qualifying hits and increase operational
passage. Higher passage under that policy does not establish greater novelty.

\FloatBarrier
\section{O.\quad Three-Seed Generation Separates Ranking from RC}

The three-seed ESM3 experiment uses 205 keyword tasks after excluding five
toxin-activity targets before generation. Seeds 2026102901, 2026102902, and
2026102903 produce 615 pairs. Each pair shares the model revision, reset random-number-generator state,
length, temperature 0.7, and decoding steps. Only the conditioned arm receives
supported InterPro spans. Lengths stay within 40--400 residues.
The procedure omits 277 unsupported and 185 out-of-range annotations and
clips 191 retained spans across 81 tasks. It tests the supported, clipped conditioning input; its outputs form a
separate cohort from the 210-pair benchmark comparison.
All 1{,}230 outputs meet the length/alphabet eligibility rule.

\input{sections/extended_seeds_table}

\input{sections/extended_seed_rc_table}

The independent bootstrap unit is the task, so all three seeds remain
together in each resample. The 615-pair generation cohort and 210-pair benchmark cohort remain separate.
The three-seed study resamples 205 tasks; each 64-task external study
resamples 64 tasks. The interval convention in Section L applies to each
comparison, including the per-seed results.
Both scorers support average ranking gains, but the stronger Swiss-Prot
search reverses complete RC: both effects are $-12.52$ pp and both intervals
exclude zero (Table~\ref{tab:extended-seed-rc}).

\paragraph{Low complexity limits interpretation.}
A single residue supplies at least 90\% of each sequence in 117/615
conditioned outputs and 431/615 unconditioned outputs. Eligibility therefore
does not imply useful sequence quality. We retain every output in the primary
analysis. A post-hoc sensitivity analysis removes pairs where either arm
meets this repetition criterion, leaving 153 pairs from 115 tasks.
The primary estimate first averages retained seeds within each task and then
weights tasks equally. MRR gains are 0.2057 $[0.1478,0.2676]$ for ProTrek
and 0.0981 $[0.0590,0.1425]$ for ProteinCLAP, with task-cluster resampling.
This selected subset supports an effect beyond extreme repetition, but does
not remove complexity as a contributor to the full-cohort difference.

\FloatBarrier
\section{P.\quad External Tasks and a Second Generator}

An external ESM3 experiment uses 64 enzyme tasks derived from CARE
\cite{yang2024care}, two seeds per
task, and a fixed pool of 137 Enzyme Commission (EC) descriptions. Each pair shares weights, lengths,
temperature, decoding steps, and seed. MRR gains are 0.3243
$[0.2388,0.4118]$ for ProTrek and 0.1114 $[0.0548,0.1760]$ for ProteinCLAP.
Task bootstraps retain both seeds. The 137 texts are distinct under both
exact text and EC-label grouping. With Swiss-Prot and the stronger sequence
search, cyclic-control complete-RC gains are $-3.12$ pp under both scorers,
with intervals $[-15.62,10.16]$ and $[-14.06,7.03]$.
A separate 16-task, three-seed ESM3 experiment yields MRR gains 0.0576
$[-0.0647,0.2087]$ and $-0.0306$ $[-0.0962,0.0206]$.
We retain this inconclusive comparison separately.

ZymCTRL \cite{munsamy2022zymctrl} tests correct versus shuffled EC conditioning on 64 tasks with two
seeds and the same 137-text ranking pool. This contrast differs from
conditioned versus unconditioned generation. A fixed cyclic $+7$ permutation
within each 16-task block changes the EC labels. Both arms share weights,
seed, temperature 1, top-$k$ 9, top-$p$ 1, repetition penalty 1.2, and a
512-token generation cap; natural stopping permits unequal realized lengths.
ProTrek MRR rises from 0.0462 to 0.6736, a gain of 0.6274
$[0.5316,0.7206]$. ProteinCLAP rises from 0.0407 to 0.1675, a gain of
0.1269 $[0.0639,0.1960]$.

\paragraph{External validity and scoring rules.}
CARE-derived ESM3 shares weights, reset random-number-generator state,
requested length, temperature 0.7, and decoding steps within each pair.
Only the conditioned arm receives InterPro annotations. Its validity rule
requires the requested sequence length and the 20 canonical amino acids.
ZymCTRL accepts canonical-amino-acid outputs of length 40--512, including
valid outputs at the generation cap. These rules replace the PDFBench
length ranges. Both external studies retain all 128 planned outputs per arm
and assign zero reciprocal rank and Recall@5 to invalid outputs.
Their protocols use average ranks for ties; neither scorer has target-score
ties in the external matrices, so valid-output ranks coincide with the
main paper's minimum-rank convention. The external ESM3 arms contain
23/128 conditioned and 84/128 unconditioned outputs with a single-residue
fraction of at least 90\%; all remain in the primary analysis.

The ZymCTRL expansion followed inspection of the original 16-task pilot.
We froze the added 48 tasks and their analysis before generating their
outputs; the 64-task total includes the pilot.
ProteinCLAP's pilot gain was 0.0657 $[-0.0408,0.2157]$; its gain on the
48 added tasks is 0.1473 $[0.0744,0.2281]$.
The 48 tasks are a subset of the 64-task total, and the aggregate intervals
are descriptive rather than a prospectively fixed confirmatory study.
One shuffled output contains a noncanonical residue; its reciprocal rank and
Recall@5 contribute zero to the unchanged 128-output denominator.
Only 5/128 pairs have equal realized lengths. ProteinCLAP truncates inputs
above 510 residues, affecting 32 correct-arm and 26 shuffled-arm outputs.
Scoring the shuffled arm against its actual supplied labels yields MRR
0.6901/0.1774 under ProTrek/ProteinCLAP, supporting response to the changed
label within this computational test. These studies do not establish enzyme
activity, training-data independence, or general generator ordering.

\FloatBarrier
\section{Q.\quad Evidence Sources and Remaining Limits}

The accompanying source package records a file-to-table provenance map and
the source CSVs for the tables. Archived source packages retain scores,
candidate sequences, protocols, search receipts, failed prechecks, and
analysis revisions. The complete two-scorer table, filtered ranking, fixed
hard-control mappings, reference-bank comparisons, and cross-scorer task
effects originate from the October 30 result consolidation.
The October 29 completion package supplies the profile search, annotation
policies, and three-seed generation. The October 30 follow-ups supply
the no-hit, low-complexity, and margin/reference decompositions.

Finite-pool simulations also sample 32, 64, or 128 alternative texts per
candidate, with 50 repetitions. Naive sampled-pool MRR overestimates
full-pool MRR; taking the reciprocal of an inclusion-probability-corrected
rank also retains bias. This experiment does not establish accurate
approximation for arbitrary large pools or measure deployment overhead.
Sequence search requires candidate sequences and a declared reference bank;
the exact-reference calibration probe additionally needs a target-to-reference
mapping. Each component therefore has different data requirements.
The remaining limits include unknown model training overlap, incomplete
description-task ontology annotations, and absent experimental functional
measurements. Computational consistency checks do not resolve these limits.

%% file: sections/extended_systems_table.tex
\begin{table*}[t]
\centering\small
\setlength{\tabcolsep}{4pt}
\begin{tabular}{lllllll}
\toprule
Scorer & Cohort & $N$ & RC (\%) & MRR & R@5 (\%) & Median rank \\
\midrule
ProTrek & CFP-Gen (three candidates) & 780 & 57.56 & 0.1900 & 28.08 & 19.5 \\
ProTrek & CFP-Gen & 260 & 61.15 & 0.1895 & 27.31 & 17.5 \\
ProTrek & ESM3 (uncond., full) & 260 & 51.15 & 0.0261 & 2.69 & 130.5 \\
ProTrek & ESM3 (InterPro) & 210 & 63.33 & 0.1520 & 21.90 & 32.0 \\
ProTrek & ProGen2 & 260 & 45.38 & 0.0236 & 1.92 & 133.5 \\
ProTrek & ProtGPT2 & 260 & 46.54 & 0.0206 & 1.54 & 134.0 \\
ProTrek & Retrieval & 131 & 0.00 & 0.4246 & 57.25 & 4.0 \\
ProTrek & ESM3 (uncond., paired) & 210 & 49.52 & 0.0215 & 1.43 & 140.0 \\
ProteinCLAP & CFP-Gen (three candidates) & 780 & 61.03 & 0.1174 & 17.05 & 33.0 \\
ProteinCLAP & CFP-Gen & 260 & 60.77 & 0.1141 & 16.54 & 32.0 \\
ProteinCLAP & ESM3 (uncond., full) & 260 & 50.00 & 0.0239 & 1.54 & 135.5 \\
ProteinCLAP & ESM3 (InterPro) & 210 & 61.90 & 0.1094 & 16.67 & 39.0 \\
ProteinCLAP & ProGen2 & 260 & 50.00 & 0.0219 & 0.77 & 115.0 \\
ProteinCLAP & ProtGPT2 & 260 & 51.15 & 0.0270 & 3.08 & 135.0 \\
ProteinCLAP & Retrieval & 131 & 0.00 & 0.2437 & 37.40 & 9.0 \\
ProteinCLAP & ESM3 (uncond., paired) & 210 & 45.71 & 0.0164 & 0.48 & 141.5 \\
\bottomrule
\end{tabular}
\caption{Full keyword panel. All rows use the original 260-entry pool, cyclic $+7$, PDFBench references, and identity threshold 0.5. RC is the mean candidate-level conjunction of eligibility, positive margin, and reference passage. Cohorts differ and overlap; these rows are not matched model comparisons.}
\label{tab:extended-systems}
\end{table*}

%% file: sections/extended_ranking_table.tex
\begin{table*}[t]
\centering\small
\setlength{\tabcolsep}{4pt}
\begin{tabular}{lllllll}
\toprule
Scorer & Pool & Metric & Cond. & Uncond. & $\Delta$ & 95\% CI \\
\midrule
ProTrek & Original & MRR & 0.1520 & 0.0215 & $+0.1305$ & $[0.0920, 0.1713]$ \\
ProTrek & Original & R@5 (pp) & 21.90 & 1.43 & $+20.48$ & $[14.76, 26.67]$ \\
ProTrek & Text deduplicated & MRR & 0.1651 & 0.0266 & $+0.1384$ & $[0.0998, 0.1792]$ \\
ProTrek & Text deduplicated & R@5 (pp) & 24.76 & 1.90 & $+22.86$ & $[17.14, 29.05]$ \\
ProTrek & Comparable labels excluded & MRR & 0.2699 & 0.0343 & $+0.2357$ & $[0.1811, 0.2929]$ \\
ProTrek & Comparable labels excluded & R@5 (pp) & 30.48 & 1.90 & $+28.57$ & $[21.90, 35.24]$ \\
ProteinCLAP & Original & MRR & 0.1094 & 0.0164 & $+0.0930$ & $[0.0658, 0.1225]$ \\
ProteinCLAP & Original & R@5 (pp) & 16.67 & 0.48 & $+16.19$ & $[11.43, 21.43]$ \\
ProteinCLAP & Text deduplicated & MRR & 0.1270 & 0.0194 & $+0.1077$ & $[0.0798, 0.1378]$ \\
ProteinCLAP & Text deduplicated & R@5 (pp) & 20.95 & 0.95 & $+20.00$ & $[14.76, 25.71]$ \\
ProteinCLAP & Comparable labels excluded & MRR & 0.1919 & 0.0216 & $+0.1704$ & $[0.1295, 0.2133]$ \\
ProteinCLAP & Comparable labels excluded & R@5 (pp) & 24.29 & 0.95 & $+23.33$ & $[17.62, 29.52]$ \\
\bottomrule
\end{tabular}
\caption{Paired ranking on all 210 matched ESM3 tasks. Each policy fixes its text pool during task resampling. R@5 arm values are percentages and differences are percentage points.}
\label{tab:extended-ranking}
\end{table*}

%% file: sections/extended_hard_table.tex
\begin{table*}[t]
\centering\small
\setlength{\tabcolsep}{4pt}
\begin{tabular}{lllll}
\toprule
Scorer & Control & Preference $\Delta$ [CI] & PDFBench RC $\Delta$ [CI] & Swiss-Prot RC $\Delta$ [CI] \\
\midrule
ProTrek & cyclic7 & $+21.43\;[13.33,29.52]$ & $+13.81\;[5.71,21.90]$ & $-3.33\;[-11.90,5.24]$ \\
ProTrek & hard\_1 & $+5.71\;[-3.33,14.29]$ & $-0.95\;[-9.52,7.62]$ & $-12.38\;[-20.48,-4.29]$ \\
ProTrek & hard\_2 & $-0.48\;[-9.52,8.57]$ & $-7.14\;[-16.19,1.90]$ & $-17.62\;[-26.19,-9.05]$ \\
ProTrek & hard\_3 & $+7.14\;[-2.38,16.19]$ & $+0.48\;[-8.57,9.52]$ & $-11.90\;[-20.48,-3.33]$ \\
ProTrek & hard\_4 & $+13.33\;[4.29,22.86]$ & $+5.71\;[-3.81,15.24]$ & $-5.71\;[-14.76,3.33]$ \\
ProTrek & hard\_5 & $+7.62\;[-0.95,16.19]$ & $+0.00\;[-8.57,8.57]$ & $-11.90\;[-20.48,-3.33]$ \\
ProTrek & all\_top3 & $+10.00\;[1.43,18.57]$ & $+4.76\;[-3.33,12.86]$ & $-2.38\;[-10.00,4.76]$ \\
ProTrek & all\_top5 & $+9.52\;[2.38,17.14]$ & $+4.76\;[-1.90,11.90]$ & $+0.00\;[-6.19,6.67]$ \\
ProteinCLAP & cyclic7 & $+26.67\;[18.57,34.76]$ & $+16.19\;[7.62,24.76]$ & $+1.90\;[-6.67,10.48]$ \\
ProteinCLAP & hard\_1 & $+14.76\;[5.71,23.81]$ & $+6.67\;[-2.38,15.71]$ & $-4.29\;[-12.86,4.76]$ \\
ProteinCLAP & hard\_2 & $+15.24\;[6.67,23.81]$ & $+8.57\;[0.00,17.14]$ & $-4.29\;[-12.86,4.29]$ \\
ProteinCLAP & hard\_3 & $+13.81\;[5.71,21.90]$ & $+6.67\;[-1.43,14.76]$ & $-6.67\;[-14.76,1.43]$ \\
ProteinCLAP & hard\_4 & $+9.05\;[0.00,18.10]$ & $+1.90\;[-6.67,10.95]$ & $-9.52\;[-18.57,-0.48]$ \\
ProteinCLAP & hard\_5 & $+1.90\;[-7.14,10.95]$ & $-4.76\;[-13.81,4.29]$ & $-13.33\;[-22.38,-4.29]$ \\
ProteinCLAP & all\_top3 & $+21.43\;[13.81,29.05]$ & $+16.19\;[9.05,23.81]$ & $+6.67\;[-0.48,13.81]$ \\
ProteinCLAP & all\_top5 & $+12.86\;[5.71,20.00]$ & $+9.52\;[2.86,16.20]$ & $+2.86\;[-3.33,9.05]$ \\
\bottomrule
\end{tabular}
\caption{Control sensitivity on the original 210 pairs, in percentage points. Preference ignores the reference gate; complete RC includes it at identity threshold 0.5. All-top rules require positive margins against every named control. Intervals use a shared bootstrap with seed 20261030.}
\label{tab:extended-hard}
\end{table*}

%% file: sections/extended_banks_table.tex
\begin{table*}[t]
\centering\small
\setlength{\tabcolsep}{4pt}
\begin{tabular}{lllllll}
\toprule
Scorer & Bank & $\tau$ & Cohort & RC count & RC (\%) & No-hit \\
\midrule
ProTrek & PDFBench & 0.4 & CFP-Gen & 98/260 & 37.69 & 103/260 \\
ProTrek & PDFBench & 0.4 & ProtGPT2 & 115/260 & 44.23 & 178/260 \\
ProTrek & PDFBench & 0.5 & CFP-Gen & 159/260 & 61.15 & 103/260 \\
ProTrek & PDFBench & 0.5 & ProtGPT2 & 121/260 & 46.54 & 178/260 \\
ProTrek & PDFBench & 0.6 & CFP-Gen & 181/260 & 69.62 & 103/260 \\
ProTrek & PDFBench & 0.6 & ProtGPT2 & 123/260 & 47.31 & 178/260 \\
ProteinCLAP & PDFBench & 0.4 & CFP-Gen & 99/260 & 38.08 & 103/260 \\
ProteinCLAP & PDFBench & 0.4 & ProtGPT2 & 124/260 & 47.69 & 178/260 \\
ProteinCLAP & PDFBench & 0.5 & CFP-Gen & 158/260 & 60.77 & 103/260 \\
ProteinCLAP & PDFBench & 0.5 & ProtGPT2 & 133/260 & 51.15 & 178/260 \\
ProteinCLAP & PDFBench & 0.6 & CFP-Gen & 184/260 & 70.77 & 103/260 \\
ProteinCLAP & PDFBench & 0.6 & ProtGPT2 & 136/260 & 52.31 & 178/260 \\
ProTrek & SwissProt & 0.4 & CFP-Gen & 58/260 & 22.31 & 89/260 \\
ProTrek & SwissProt & 0.4 & ProtGPT2 & 92/260 & 35.38 & 129/260 \\
ProTrek & SwissProt & 0.5 & CFP-Gen & 106/260 & 40.77 & 89/260 \\
ProTrek & SwissProt & 0.5 & ProtGPT2 & 119/260 & 45.77 & 129/260 \\
ProTrek & SwissProt & 0.6 & CFP-Gen & 153/260 & 58.85 & 89/260 \\
ProTrek & SwissProt & 0.6 & ProtGPT2 & 124/260 & 47.69 & 129/260 \\
ProteinCLAP & SwissProt & 0.4 & CFP-Gen & 61/260 & 23.46 & 89/260 \\
ProteinCLAP & SwissProt & 0.4 & ProtGPT2 & 109/260 & 41.92 & 129/260 \\
ProteinCLAP & SwissProt & 0.5 & CFP-Gen & 108/260 & 41.54 & 89/260 \\
ProteinCLAP & SwissProt & 0.5 & ProtGPT2 & 133/260 & 51.15 & 129/260 \\
ProteinCLAP & SwissProt & 0.6 & CFP-Gen & 155/260 & 59.62 & 89/260 \\
ProteinCLAP & SwissProt & 0.6 & ProtGPT2 & 135/260 & 51.92 & 129/260 \\
\bottomrule
\end{tabular}
\caption{Reference-bank and threshold sensitivity under standardized MMseqs2 searches and cyclic $+7$ controls. No-hit remains an unresolved search state even though the operational gate permits it.}
\label{tab:extended-banks}
\end{table*}

%% file: sections/extended_seeds_table.tex
\begin{table*}[t]
\centering\small
\setlength{\tabcolsep}{4pt}
\begin{tabular}{lllllll}
\toprule
Scorer & Seed & $N$ pairs & Cond. MRR & Uncond. MRR & $\Delta$ & 95\% CI \\
\midrule
ProTrek & pooled & 615 & 0.1608 & 0.0158 & $+0.1449$ & $[0.1141, 0.1778]$ \\
ProTrek & 2026102901 & 205 & 0.1458 & 0.0158 & $+0.1301$ & $[0.0947, 0.1688]$ \\
ProTrek & 2026102902 & 205 & 0.1742 & 0.0144 & $+0.1597$ & $[0.1186, 0.2042]$ \\
ProTrek & 2026102903 & 205 & 0.1623 & 0.0173 & $+0.1450$ & $[0.1070, 0.1849]$ \\
ProteinCLAP & pooled & 615 & 0.0976 & 0.0173 & $+0.0803$ & $[0.0582, 0.1046]$ \\
ProteinCLAP & 2026102901 & 205 & 0.0990 & 0.0156 & $+0.0834$ & $[0.0571, 0.1126]$ \\
ProteinCLAP & 2026102902 & 205 & 0.0895 & 0.0203 & $+0.0692$ & $[0.0434, 0.0971]$ \\
ProteinCLAP & 2026102903 & 205 & 0.1042 & 0.0160 & $+0.0882$ & $[0.0611, 0.1180]$ \\
\bottomrule
\end{tabular}
\caption{ESM3 generation on 205 tasks with three seeds. Pooled intervals resample tasks while keeping all seeds. The 210-pair benchmark cohort is separate.}
\label{tab:extended-seeds}
\end{table*}

%% file: sections/extended_seed_rc_table.tex
\begin{table*}[t]
\centering\small
\setlength{\tabcolsep}{4pt}
\begin{tabular}{lllllll}
\toprule
Scorer & Bank & Search & Cond. (\%) & Uncond. (\%) & $\Delta$ (pp) & 95\% CI \\
\midrule
ProTrek & PDFBench & original & 60.65 & 48.46 & $+12.20$ & $[6.34, 18.21]$ \\
ProteinCLAP & PDFBench & original & 61.79 & 48.13 & $+13.66$ & $[7.48, 20.16]$ \\
ProTrek & PDFBench & sensitive & 53.33 & 48.29 & $+5.04$ & $[-0.98, 11.22]$ \\
ProteinCLAP & PDFBench & sensitive & 53.17 & 47.80 & $+5.37$ & $[-0.65, 11.54]$ \\
ProTrek & SwissProt & original & 52.68 & 47.48 & $+5.20$ & $[-0.65, 11.22]$ \\
ProteinCLAP & SwissProt & original & 52.20 & 46.83 & $+5.37$ & $[-0.81, 11.54]$ \\
ProTrek & SwissProt & sensitive & 34.15 & 46.67 & $-12.52$ & $[-18.37, -6.50]$ \\
ProteinCLAP & SwissProt & sensitive & 33.33 & 45.85 & $-12.52$ & $[-18.54, -6.67]$ \\
\bottomrule
\end{tabular}
\caption{Complete RC on 615 pairs with cyclic $+7$ and identity threshold 0.5. Original search uses sensitivity 5.7 and maximum five hits; sensitive search uses 7.5 and 300. All intervals use 205 task clusters.}
\label{tab:extended-seed-rc}
\end{table*}

%% file: sections/supplement_artifact_map.tex
\FloatBarrier
\section{R.\quad Study Artifact Map}
\label{sec:s-extended-artifacts}

Table~\ref{tab:s-extended-artifacts} complements the benchmark inventory in
Section~A with provenance for the studies reported in Sections~L--Q. The manuscript source
includes \path{sections/supplement_evidence_sources.json}, which records each
group's repository-relative directory, exact file names, SHA-256 checksums,
and the consolidated table labels. Paths identify the retained project
archive; they do not assert that every artifact is already available in
the public repository. This index introduces no additional experiments.

\begin{table}[ht]
\centering\small
\begin{tabular}{lp{0.82\columnwidth}}
\toprule
ID & Reported study and source records \\
\midrule
E1 & L--O: benchmark cohorts and 205 tasks $\times$ 3 seeds. Six consolidated metric/effect CSVs. \\
E2 & O: sequence-composition sensitivity on 615 pairs. Protocol, frozen inputs, group counts, ranking-effect CSV. \\
E3 & P: CARE-derived ESM3, 16 tasks $\times$ 3 seeds. Definitions, input manifest, two-scorer CARE JSONs. \\
E4 & P: CARE-derived ESM3, 64 tasks $\times$ 2 seeds. Frozen protocol, tasks, pool, schedule, report, hashes. \\
E5 & P: ZymCTRL, 64 tasks $\times$ 2 seeds, including the pilot. Protocol, tasks, schedule, pool, report, hashes. \\
E6 & L--O: annotation policy, profile search, three-seed generation. Completion report and execution/source pointers. \\
E7 & N: original 210 pairs, observed-hit and coverage analyses. Retained observed-hit analysis report. \\
E8 & M: original 210 pairs, hard-control RC components. Retained semantic-hard decomposition report. \\
\bottomrule
\end{tabular}
\caption{Provenance for the reported studies. The machine-readable source map supplies exact paths and hashes for each row. E2 reanalyzes the three-seed cohort; E3's 16-task generation is separate from E4. The ZymCTRL pilot and added tasks are parts of E5, not additional independent cohorts.}
\label{tab:s-extended-artifacts}
\end{table}

The reported analyses retain their original cohort denominators, protocols,
and review status. File-hash and transcription checks establish source
consistency, separate from independent scientific validation.

%% file: main.bbl
\begin{thebibliography}{28}
\providecommand{\natexlab}[1]{#1}

\bibitem[{Ashburner et~al.(2000)Ashburner, Ball, Blake, Botstein, Butler,
  Cherry, Davis, Dolinski, Dwight, Eppig et~al.}]{ashburner2000go}
Ashburner, M.; Ball, C.~A.; Blake, J.~A.; Botstein, D.; Butler, H.; Cherry,
  J.~M.; Davis, A.~P.; Dolinski, K.; Dwight, S.~S.; Eppig, J.~T.; et~al. 2000.
\newblock Gene Ontology: Tool for the Unification of Biology.
\newblock \emph{Nature Genetics}, 25(1): 25--29.

\bibitem[{Blum et~al.(2025)Blum, Andreeva, Florentino, Chuguransky, Grego,
  Hobbs, Pinto, Orr, Paysan-Lafosse, Ponamareva, Salazar, Bordin, Bork, Bridge,
  Colwell, Gough, Haft, Letunic, Llinares-L{\'o}pez, Marchler-Bauer,
  Meng-Papaxanthos, Mi, Natale, Orengo, Pandurangan, Piovesan, Rivoire,
  Sigrist, Thanki, Thibaud-Nissen, Thomas, Tosatto, Wu, and
  Bateman}]{blum2025interpro}
Blum, M.; Andreeva, A.; Florentino, L.~C.; Chuguransky, S.~R.; Grego, T.;
  Hobbs, E.; Pinto, B.~L.; Orr, A.; Paysan-Lafosse, T.; Ponamareva, I.;
  Salazar, G.~A.; Bordin, N.; Bork, P.; Bridge, A.; Colwell, L.; Gough, J.;
  Haft, D.~H.; Letunic, I.; Llinares-L{\'o}pez, F.; Marchler-Bauer, A.;
  Meng-Papaxanthos, L.; Mi, H.; Natale, D.~A.; Orengo, C.~A.; Pandurangan,
  A.~P.; Piovesan, D.; Rivoire, C.; Sigrist, C. J.~A.; Thanki, N.;
  Thibaud-Nissen, F.; Thomas, P.~D.; Tosatto, S. C.~E.; Wu, C.~H.; and Bateman,
  A. 2025.
\newblock {InterPro}: The Protein Sequence Classification Resource in 2025.
\newblock \emph{Nucleic Acids Research}, 53(D1): D444--D456.

\bibitem[{Eddy(2011)}]{eddy2011hmmer}
Eddy, S.~R. 2011.
\newblock Accelerated Profile {HMM} Searches.
\newblock \emph{PLoS Computational Biology}, 7(10): e1002195.

\bibitem[{Ferruz, Schmidt, and H{\"o}cker(2022)}]{ferruz2022protgpt2}
Ferruz, N.; Schmidt, S.; and H{\"o}cker, B. 2022.
\newblock {ProtGPT2} is a Deep Unsupervised Language Model for Protein Design.
\newblock \emph{Nature Communications}, 13(1): 4348.

\bibitem[{Gao et~al.(2025)Gao, Wang, Tan, Xu, Liu, Hu, Chao, Zhang, and
  Li}]{gao2025pfmbench}
Gao, Z.; Wang, H.; Tan, C.; Xu, C.; Liu, M.; Hu, B.; Chao, L.; Zhang, X.; and
  Li, S.~Z. 2025.
\newblock {PFMBench}: Protein Foundation Model Benchmark.
\newblock arXiv:2506.14796.

\bibitem[{Gebru et~al.(2021)Gebru, Morgenstern, Vecchione, Vaughan, Wallach,
  Daum{\'e}~III, and Crawford}]{gebru2021datasheets}
Gebru, T.; Morgenstern, J.; Vecchione, B.; Vaughan, J.~W.; Wallach, H.;
  Daum{\'e}~III, H.; and Crawford, K. 2021.
\newblock Datasheets for Datasets.
\newblock \emph{Communications of the ACM}, 64(12): 86--92.

\bibitem[{Geirhos et~al.(2020)Geirhos, Jacobsen, Michaelis, Zemel, Brendel,
  Bethge, and Wichmann}]{geirhos2020shortcut}
Geirhos, R.; Jacobsen, J.-H.; Michaelis, C.; Zemel, R.; Brendel, W.; Bethge,
  M.; and Wichmann, F.~A. 2020.
\newblock Shortcut Learning in Deep Neural Networks.
\newblock \emph{Nature Machine Intelligence}, 2(11): 665--673.

\bibitem[{Gururangan et~al.(2018)Gururangan, Swayamdipta, Levy, Schwartz,
  Bowman, and Smith}]{gururangan2018annotation}
Gururangan, S.; Swayamdipta, S.; Levy, O.; Schwartz, R.; Bowman, S.~R.; and
  Smith, N.~A. 2018.
\newblock Annotation Artifacts in Natural Language Inference Data.
\newblock In \emph{Proceedings of the 2018 Conference of the North American
  Chapter of the Association for Computational Linguistics: Human Language
  Technologies, Volume 2 (Short Papers)}, 107--112.

\bibitem[{Hayes et~al.(2025)Hayes, Rao, Akin, Sofroniew, Oktay, Lin, Verkuil,
  Tran, Deaton, Wiggert, Badkundri, Shafkat, Gong, Derry, Molina, Thomas, Khan,
  Mishra, Kim, Bartie, Nemeth, Hsu, Sercu, Candido, and Rives}]{hayes2025esm3}
Hayes, T.; Rao, R.; Akin, H.; Sofroniew, N.~J.; Oktay, D.; Lin, Z.; Verkuil,
  R.; Tran, V.~Q.; Deaton, J.; Wiggert, M.; Badkundri, R.; Shafkat, I.; Gong,
  J.; Derry, A.; Molina, R.~S.; Thomas, N.; Khan, Y.~A.; Mishra, C.; Kim, C.;
  Bartie, L.~J.; Nemeth, M.; Hsu, P.~D.; Sercu, T.; Candido, S.; and Rives, A.
  2025.
\newblock Simulating 500 Million Years of Evolution with a Language Model.
\newblock \emph{Science}, 387(6736): 850--858.

\bibitem[{Hsieh et~al.(2025)Hsieh, Wang, Zhang, Xue, Ye, Huang, Zheng, and
  Gu}]{hsieh2025multimodalplm}
Hsieh, C.-Y.; Wang, X.; Zhang, D.; Xue, D.; Ye, F.; Huang, S.; Zheng, Z.; and
  Gu, Q. 2025.
\newblock Elucidating the Design Space of Multimodal Protein Language Models.
\newblock In \emph{Proceedings of the 42nd International Conference on Machine
  Learning}, volume 267 of \emph{Proceedings of Machine Learning Research},
  24156--24175. PMLR.

\bibitem[{Kuang et~al.(2025)Kuang, Liu, Wang, Sun, Ji, and
  Wu}]{kuang2025pdfbench}
Kuang, J.; Liu, N.; Wang, J.; Sun, C.; Ji, T.; and Wu, Y. 2025.
\newblock {PDFBench}: A Benchmark for De novo Protein Design from Function.
\newblock \emph{arXiv preprint arXiv:2505.20346}.

\bibitem[{Lin et~al.(2023)Lin, Akin, Rao, Hie, Zhu, Lu, Smetanin, Verkuil,
  Kabeli, Shmueli, dos Santos~Costa, Fazel-Zarandi, Sercu, Candido, and
  Rives}]{lin2023evolutionary}
Lin, Z.; Akin, H.; Rao, R.; Hie, B.; Zhu, Z.; Lu, W.; Smetanin, N.; Verkuil,
  R.; Kabeli, O.; Shmueli, Y.; dos Santos~Costa, A.; Fazel-Zarandi, M.; Sercu,
  T.; Candido, S.; and Rives, A. 2023.
\newblock Evolutionary-Scale Prediction of Atomic-Level Protein Structure with
  a Language Model.
\newblock \emph{Science}, 379(6637): 1123--1130.

\bibitem[{Liu et~al.(2025)Liu, Li, Li, Gitter, Zhu, Lu, Xu, Nie, Ramanathan,
  Xiao, Tang, Guo, and Anandkumar}]{liu2025text}
Liu, S.; Li, Y.; Li, Z.; Gitter, A.; Zhu, Y.; Lu, J.; Xu, Z.; Nie, W.;
  Ramanathan, A.; Xiao, C.; Tang, J.; Guo, H.; and Anandkumar, A. 2025.
\newblock A Text-Guided Protein Design Framework.
\newblock \emph{Nature Machine Intelligence}, 7(4): 580--591.

\bibitem[{Mistry et~al.(2021)Mistry, Chuguransky, Williams, Qureshi, Salazar,
  Sonnhammer, Tosatto, Paladin, Raj, Richardson, Finn, and
  Bateman}]{mistry2021pfam}
Mistry, J.; Chuguransky, S.; Williams, L.; Qureshi, M.; Salazar, G.~A.;
  Sonnhammer, E. L.~L.; Tosatto, S. C.~E.; Paladin, L.; Raj, S.; Richardson,
  L.~J.; Finn, R.~D.; and Bateman, A. 2021.
\newblock {Pfam}: The Protein Families Database in 2021.
\newblock \emph{Nucleic Acids Research}, 49(D1): D412--D419.

\bibitem[{Mitchell et~al.(2015)Mitchell, Chang, Daugherty, Fraser, Hunter,
  Lopez, McAnulla, McMenamin, Nuka, Pesseat, Sangrador-Vegas, Scheremetjew,
  Rato, Yong, Bateman, Punta, Attwood, Sigrist, Redaschi, Rivoire, Xenarios,
  Kahn, Guyot, Bork, Letunic, Gough, Oates, Haft, Huang, Natale, Wu, Orengo,
  Sillitoe, Mi, Thomas, and Finn}]{mitchell2015interpro}
Mitchell, A.; Chang, H.-Y.; Daugherty, L.; Fraser, M.; Hunter, S.; Lopez, R.;
  McAnulla, C.; McMenamin, C.; Nuka, G.; Pesseat, S.; Sangrador-Vegas, A.;
  Scheremetjew, M.; Rato, C.; Yong, S.-Y.; Bateman, A.; Punta, M.; Attwood,
  T.~K.; Sigrist, C. J.~A.; Redaschi, N.; Rivoire, C.; Xenarios, I.; Kahn, D.;
  Guyot, D.; Bork, P.; Letunic, I.; Gough, J.; Oates, M.; Haft, D.; Huang, H.;
  Natale, D.~A.; Wu, C.~H.; Orengo, C.; Sillitoe, I.; Mi, H.; Thomas, P.~D.;
  and Finn, R.~D. 2015.
\newblock The {InterPro} Protein Families Database: The Classification Resource
  after 15 Years.
\newblock \emph{Nucleic Acids Research}, 43(D1): D213--D221.

\bibitem[{Mitchell et~al.(2019)Mitchell, Wu, Zaldivar, Barnes, Vasserman,
  Hutchinson, Spitzer, Raji, and Gebru}]{mitchell2019model}
Mitchell, M.; Wu, S.; Zaldivar, A.; Barnes, P.; Vasserman, L.; Hutchinson, B.;
  Spitzer, E.; Raji, I.~D.; and Gebru, T. 2019.
\newblock Model Cards for Model Reporting.
\newblock In \emph{Proceedings of the Conference on Fairness, Accountability,
  and Transparency}, 220--229.

\bibitem[{Munsamy et~al.(2022)Munsamy, Lindner, Lorenz, and
  Ferruz}]{munsamy2022zymctrl}
Munsamy, G.; Lindner, S.; Lorenz, P.; and Ferruz, N. 2022.
\newblock {ZymCTRL}: a conditional language model for the controllable
  generation of artificial enzymes.
\newblock In \emph{Machine Learning for Structural Biology Workshop, NeurIPS}.

\bibitem[{Nijkamp et~al.(2023)Nijkamp, Ruffolo, Weinstein, Naik, and
  Madani}]{nijkamp2023progen2}
Nijkamp, E.; Ruffolo, J.~A.; Weinstein, E.~N.; Naik, N.; and Madani, A. 2023.
\newblock {ProGen2}: Exploring the Boundaries of Protein Language Models.
\newblock \emph{Cell Systems}, 14(11): 968--978.e3.

\bibitem[{Ross, Hughes, and Doshi-Velez(2017)}]{ross2017right}
Ross, A.~S.; Hughes, M.~C.; and Doshi-Velez, F. 2017.
\newblock Right for the Right Reasons: Training Differentiable Models by
  Constraining their Explanations.
\newblock In \emph{Proceedings of the Twenty-Sixth International Joint
  Conference on Artificial Intelligence}, 2662--2670.

\bibitem[{Steinegger and S{\"o}ding(2017)}]{steinegger2017mmseqs2}
Steinegger, M.; and S{\"o}ding, J. 2017.
\newblock {MMseqs2} Enables Sensitive Protein Sequence Searching for the
  Analysis of Massive Data Sets.
\newblock \emph{Nature Biotechnology}, 35(11): 1026--1028.

\bibitem[{Su et~al.(2025)Su, He, You, Jiang, Zhou, Zhang, Wang, Su, Tolstoy,
  Chang, Lu, and Yuan}]{su2024protrek}
Su, J.; He, Y.; You, S.; Jiang, S.; Zhou, X.; Zhang, X.; Wang, Y.; Su, X.;
  Tolstoy, I.; Chang, X.; Lu, H.; and Yuan, F. 2025.
\newblock A Trimodal Protein Language Model Enables Advanced Protein Searches.
\newblock \emph{Nature Biotechnology}.

\bibitem[{{The Gene Ontology Consortium}(2026)}]{geneontology2026}
{The Gene Ontology Consortium}. 2026.
\newblock The Gene Ontology Knowledgebase in 2026.
\newblock \emph{Nucleic Acids Research}, 54(D1): D1779--D1792.

\bibitem[{{The UniProt Consortium}(2025)}]{uniprot2025}
{The UniProt Consortium}. 2025.
\newblock {UniProt}: The Universal Protein Knowledgebase in 2025.
\newblock \emph{Nucleic Acids Research}, 53(D1): D609--D617.

\bibitem[{Truong~Jr and Bepler(2025)}]{truong2025poet2}
Truong~Jr, T.; and Bepler, T. 2025.
\newblock Understanding Protein Function with a Multimodal Retrieval-Augmented
  Foundation Model.
\newblock In \emph{Advances in Neural Information Processing Systems},
  volume~38, 53167--53222.

\bibitem[{Wilson(1927)}]{wilson1927probable}
Wilson, E.~B. 1927.
\newblock Probable Inference, the Law of Succession, and Statistical Inference.
\newblock \emph{Journal of the American Statistical Association}, 22(158):
  209--212.

\bibitem[{Wu et~al.(2025)Wu, Liu, Zhu, Zhao, Kihara, and
  Xu}]{wu2025proteinlanguage}
Wu, Q.; Liu, Z.; Zhu, H.; Zhao, Y.; Kihara, D.; and Xu, M. 2025.
\newblock Aligning Proteins and Language: A Foundation Model for Protein
  Retrieval.
\newblock arXiv:2506.08023.

\bibitem[{Yang et~al.(2024)Yang, Mora, Liu, Wittmann, Anandkumar, Arnold, and
  Yue}]{yang2024care}
Yang, J.; Mora, A.; Liu, S.; Wittmann, B.~J.; Anandkumar, A.; Arnold, F.~H.;
  and Yue, Y. 2024.
\newblock {CARE}: a Benchmark Suite for the Classification and Retrieval of
  Enzymes.
\newblock In \emph{Advances in Neural Information Processing Systems},
  volume~37.

\bibitem[{Ye et~al.(2025)Ye, Zheng, Xue, Shen, Wang, Ma, Wang, Wang, Zhou, and
  Gu}]{ye2024proteinbench}
Ye, F.; Zheng, Z.; Xue, D.; Shen, Y.; Wang, L.; Ma, Y.; Wang, Y.; Wang, X.;
  Zhou, X.; and Gu, Q. 2025.
\newblock ProteinBench: A Holistic Evaluation of Protein Foundation Models.
\newblock In \emph{International Conference on Learning Representations},
  volume 2025, 29857--29891.

\end{thebibliography}
